\documentclass[10pt,twocolumn,letterpaper]{article}

\usepackage[pagenumbers]{cvpr}

\usepackage{microtype}

\usepackage{pifont}
\usepackage{bm}
\usepackage{multirow}

\usepackage{stfloats}

\usepackage{colortbl}

\definecolor{cvprblue}{rgb}{0.21,0.49,0.74}
\usepackage[breaklinks,colorlinks,allcolors=cvprblue]{hyperref}

\def\confName{CVPR}
\def\confYear{2027}

\title{
KRIOS: Knowledge Boundary-Grounded On-Policy Self-Distillation
for Medical Vision-Language Models
}

\author{\parbox{\dimexpr\textwidth-2\tabcolsep\relax}{\centering
\large
Guanyu Chen$^{1,2}$, Jia Han$^{3}$, Ying Chen$^{4}$, Jingchi Liao$^{5}$, Zengxiang Li$^{6}$, Qiankun Li$^{7,*}$\\[4pt]
{\small
\mbox{$^{1}$Hefei Institutes of Physical Science, Chinese Academy of Sciences}\quad \mbox{$^{2}$University of Science and Technology of China}\\
\mbox{$^{3}$Anhui University}\quad \mbox{$^{4}$Shenzhen Research Institute, The Chinese University of Hong Kong}\quad \mbox{$^{5}$Duke-NUS Medical School}\\
\mbox{$^{6}$SingHealth Duke-NUS Artificial Intelligence in Medicine Institute}\quad \mbox{$^{7}$Nanyang Technological University}\endgraf}
}}

\begin{document}
\raggedbottom
\maketitle
\begingroup\renewcommand{\thefootnote}{*}\footnotetext[1]{Corresponding author: Qiankun Li.}\endgroup
\begin{figure*}[t]
  \centering
  \includegraphics[width=.90\textwidth,trim=0 21bp 0 14bp,clip]{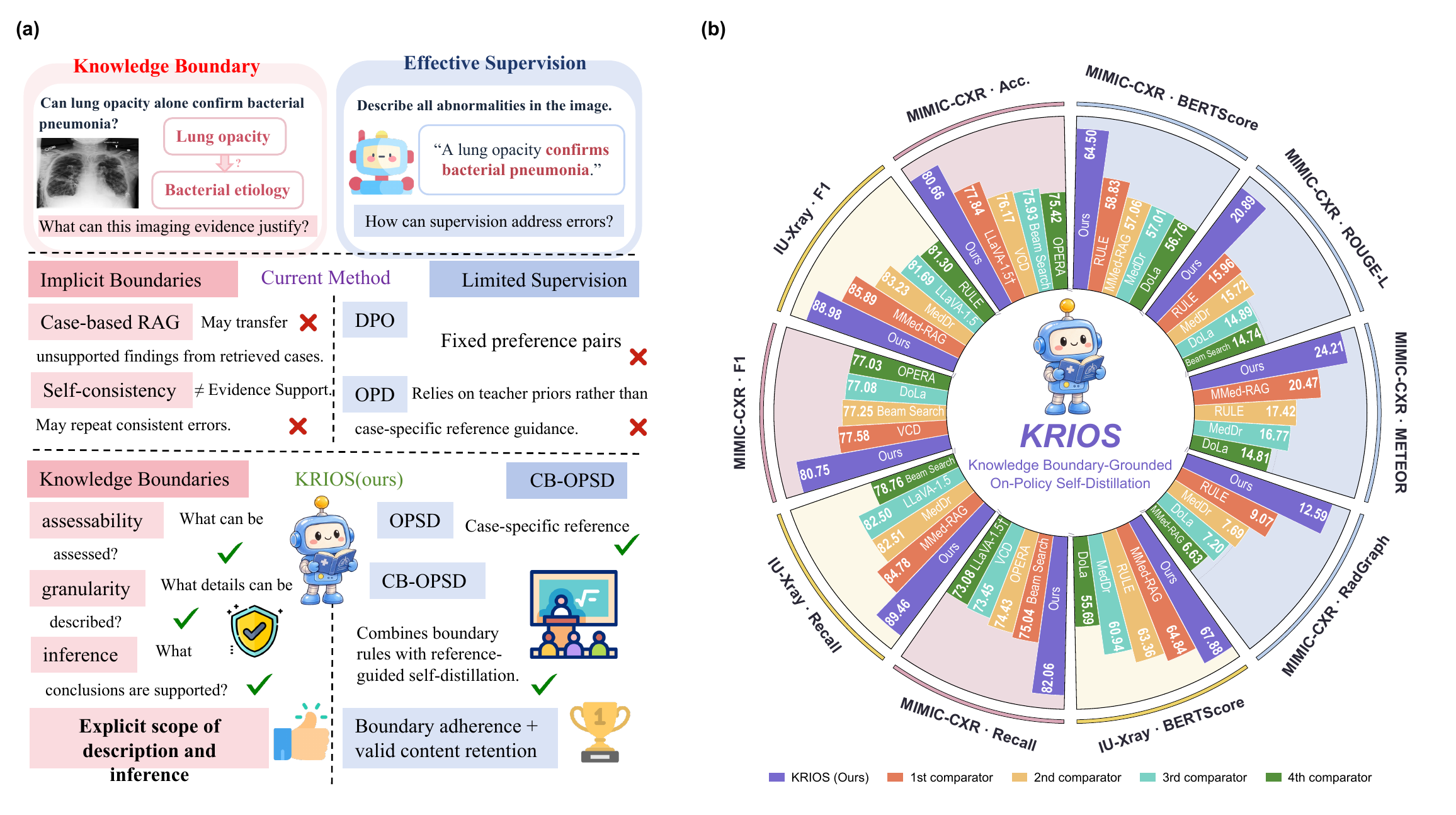}
  \caption{\textbf{KRIOS: Motivation, Methodological Advantages, and Performance Comparison.} (a) Illustration of the limitations of existing methods and the advantages of KRIOS in explicit knowledge boundary guidance and clinically grounded self-distillation. (b) Quantitative performance comparison on IU-Xray and MIMIC-CXR for report generation and VQA, highlighting KRIOS against competing methods. }
  \label{fig:krios_motivation_results}
\end{figure*}

\begin{abstract}
Medical Large Vision-Language Models (Med-LVLMs) have demonstrated promising capabilities in medical image interpretation and clinical reasoning. However, limited visual grounding and overreliance on linguistic priors may lead to unsupported diagnostic inferences that exceed the imaging modality's capabilities. Existing hallucination mitigation methods primarily focus on generation reliability and knowledge supplementation, while current alignment strategies lack explicit modality-specific diagnostic guidance. To address these limitations, we propose \textbf{KRIOS}, a knowledge boundary-aware Med-LVLM that integrates modality-specific knowledge boundary rules with clinical boundary-aware on-policy self-distillation. First, we introduce \textbf{Modality-Specific Knowledge Boundary Rules} to characterize finding assessability, descriptive granularity, and diagnostic support strength, constraining unsupported clinical inferences.
Second, we develop \textbf{Clinical Boundary-Aware On-Policy Self-Distillation (CB-OPSD)}, which moves beyond static rule prompting by integrating modality-specific diagnostic boundaries into on-policy self-distillation, leveraging teacher-guided learning on student-generated trajectories to promote clinically grounded diagnostic reasoning.
 Complementary reference-sequence supervision further reinforces clinically relevant information. Experiments on IU-Xray and MIMIC-CXR demonstrate that KRIOS outperforms existing methods in both medical report generation and visual question answering. Notably, KRIOS achieves an average report generation score of \textbf{30.55} on MIMIC-CXR and a VQA F1 score of \textbf{88.98} on IU-Xray, surpassing the strongest baselines by \textbf{5.23} and \textbf{3.09} points.
\end{abstract}

\section{Introduction}
\label{sec:intro}
Artificial Intelligence (AI) has been increasingly integrated into healthcare, driving significant advances in medical diagnosis and clinical decision support~\cite{esteva2019guide,miccai-two,tu2024towards}. Among these advances, Medical Large Vision-Language Models (Med-LVLMs) have emerged as a promising paradigm for intelligent medical systems, demonstrating considerable potential in diagnostic assistance and complex clinical reasoning~\cite{llava-med,miccai-one,miccai-three}. However, their reliance on powerful language models, coupled with limited visual grounding, may lead to an overdependence on linguistic priors. Consequently, models may overlook imaging evidence or overinterpret observed findings, producing unsupported diagnoses that exceed the imaging modality's diagnostic capabilities~\cite{chang2025medheval,xia2024cares}. In high-stakes healthcare settings, such hallucinations can mislead clinical decisions and compromise patient safety~\cite{royer2026multimedevalbenchmarktoolkitevaluating}.

Existing approaches to mitigating medical hallucinations mainly follow two directions: decoding-based strategies and Retrieval-Augmented Generation (RAG). Decoding-based methods reduce hallucinations by modifying generation behavior without additional training~\cite{DoLa,Opera,VCD}, while RAG-based methods enhance factual grounding by incorporating historical reports and external medical knowledge~\cite{FactMMARG,rule,MMedRAG}. However, these approaches primarily focus on generation reliability and knowledge supplementation, without explicitly defining modality-specific diagnostic boundaries. Consequently, models may still overinterpret imaging findings or transform medically plausible associations into unsupported diagnostic conclusions.

Beyond these approaches, post-training alignment techniques have been widely explored to improve model reliability. Direct Preference Optimization (DPO) aligns models using fixed preference pairs~\cite{rafailov2023dpo}, while On-Policy Distillation (OPD) transfers teacher supervision to student-generated trajectories~\cite{agarwal2024onpolicy}. On-Policy Self-Distillation (OPSD) further leverages privileged reference information to provide supervision from the same model, reducing reliance on a separate teacher~\cite{zhao2026opsd}. Nevertheless, these alignment strategies do not explicitly incorporate modality-specific diagnostic boundaries into trajectory-level supervision. Bridging such learning strategies with clinical evidence and diagnostic constraints remains an important challenge for reliable generation in medical imaging tasks.

To address these challenges, we propose \textbf{KRIOS}, a knowledge boundary-aware Med-LVLM that integrates modality-specific knowledge boundary rules with clinical boundary-aware on-policy self-distillation for reliable medical generation. First, we introduce \textbf{Modality-Specific Knowledge Boundary Rules}, which characterize imaging capabilities through finding assessability, descriptive granularity, and diagnostic support strength, explicitly distinguishing image-supported observations from unsupported diagnostic inferences. These rules provide diagnostic constraints alongside historical case references to guide clinical interpretation. Second, we develop \textbf{Clinical Boundary-Aware On-Policy Self-Distillation (CB-OPSD)}, which incorporates boundary guidance into student-generated trajectories through reference-conditioned teacher supervision. Building upon on-policy self-distillation~\cite{zhao2026opsd}, a teacher instantiated from the same backbone leverages case-specific reference information to provide token-level distributional supervision on the student's own generated prefixes, without requiring a separate larger model. A complementary reference-sequence objective further reinforces clinically relevant information and stabilizes generation. Together, KRIOS integrates explicit diagnostic boundaries with clinically grounded self-distillation to mitigate unsupported clinical inferences.
Experiments on IU-Xray and MIMIC-CXR demonstrate the effectiveness of KRIOS in both medical report generation and VQA. Notably, KRIOS achieves an average report generation score of \textbf{30.55} on MIMIC-CXR and a VQA F1 score of \textbf{88.98} on IU-Xray, surpassing the strongest baselines by \textbf{5.23} and \textbf{3.09} points, respectively.

Our main contributions are summarized as follows:

\ding{182}~We propose \textbf{KRIOS}, a knowledge boundary-aware Med-LVLM that integrates modality-specific knowledge boundary rules with clinical boundary-aware on-policy self-distillation to enhance evidence-grounded diagnostic reasoning and clinical reliability.

\ding{183}~We introduce \textbf{Modality-Specific Knowledge Boundary Rules}, which characterize finding assessability, descriptive granularity, and diagnostic support strength to distinguish imaging-supported observations from inferences beyond the modality's diagnostic capabilities.

\ding{184}~We develop \textbf{Clinical Boundary-Aware On-Policy Self-Distillation (CB-OPSD)}, which combines knowledge boundary guidance with reference-conditioned teacher supervision on student-generated trajectories, promoting clinically grounded reasoning and mitigating unsupported diagnostic inferences in the generated responses.

\section{Related Work}
\label{sec:related_work}

\subsection{Hallucination Mitigation in Med-LVLMs}
Medical vision-language models jointly model medical images and natural language for report generation and VQA. Domain-specific pre-training and instruction tuning improve their understanding of medical concepts and clinical tasks~\cite{llava-med,tu2024towards}. Nevertheless, these models can still produce findings inconsistent with the image or unsupported diagnostic conclusions~\cite{chang2025medheval,xia2024cares}. Model adaptation, preference optimization, and decoding interventions have been explored to improve factuality~\cite{rule,MMedRAG,Opera,VCD}, while limitations in internal knowledge motivate the use of external references.

Retrieval-augmented generation supplies historical cases, reference reports, and medical knowledge as additional clinical context~\cite{li2019knowledge,FactMMARG}. Research has progressed from retrieving relevant content to selecting evidence, calibrating context quantity, and improving how generators use retrieved information. RULE calibrates retrieval contexts and uses preference fine-tuning to mitigate over-reliance on retrieved content~\cite{rule}. MMed-RAG combines domain-aware retrieval, adaptive context selection, and preference fine-tuning to improve factuality in medical multimodal generation~\cite{MMedRAG}. These studies highlight the importance of both retrieval quality and evidence utilization, motivating us to combine case references with explicit medical knowledge guidance.

\subsection{Knowledge Boundaries in Medical AI}
Medical knowledge enhancement introduces knowledge graphs, entity descriptions, and structured clinical relations to strengthen the semantic connection between images and text. Knowledge-driven report generation explicitly organizes abnormalities and their relations to support report planning and expression~\cite{li2019knowledge}. In medical vision-language pre-training, entity descriptions and structured knowledge improve medical concept representation and recognition~\cite{wu2023medklip,zhang2023knowledge}. These approaches complement implicit model knowledge with explicit clinical semantics.

Beyond knowledge content, its applicability also affects generation reliability. A finding--disease association does not imply that the current image supports a definitive diagnosis. Prior studies improve retrieval relevance, knowledge conflict handling, and context utilization~\cite{rule,MMedRAG,niu2024ragtruth}, but introducing relevant knowledge does not automatically ensure that diagnostic conclusions are supported by imaging evidence. Existing research primarily focuses on medical concepts and their semantic associations; specifying the applicability of medical knowledge to a particular imaging modality and using it to constrain diagnostic inference remain challenging.

\subsection{Preference and On-Policy Alignment}
Supervised fine-tuning and preference optimization are widely used to improve generative behavior. The former learns from reference sequences, whereas direct preference optimization adapts models through preferred and dispreferred responses~\cite{rafailov2023dpo}. Preference learning has also been applied to medical multimodal generation to mitigate retrieval dependence and improve factuality~\cite{rule,MMedRAG}. However, fixed training examples have limited coverage, and reference-prefix training may not adequately cover contexts encountered during autonomous generation.

On-policy distillation provides teacher supervision on student-sampled trajectories, bringing the training distribution closer to the student's generation behavior~\cite{agarwal2024onpolicy}. On-policy self-distillation further exploits the same model's informational advantage under privileged reference context to supervise student-generated prefixes, reducing reliance on a separate teacher~\cite{zhao2026opsd}. These studies provide a foundation for reference-guided learning on the model's own trajectories and motivate trajectory-based learning of medical diagnostic boundaries. However, providing sustained, effective clinical guidance in student-generated contexts while balancing diagnostic caution and report completeness remains a challenge.

\section{Methodology}
\label{sec:methodology}

\subsection{Overview}
\label{subsec:overview}

\begin{figure*}[t]
  \centering
  \includegraphics[width=.90\textwidth]{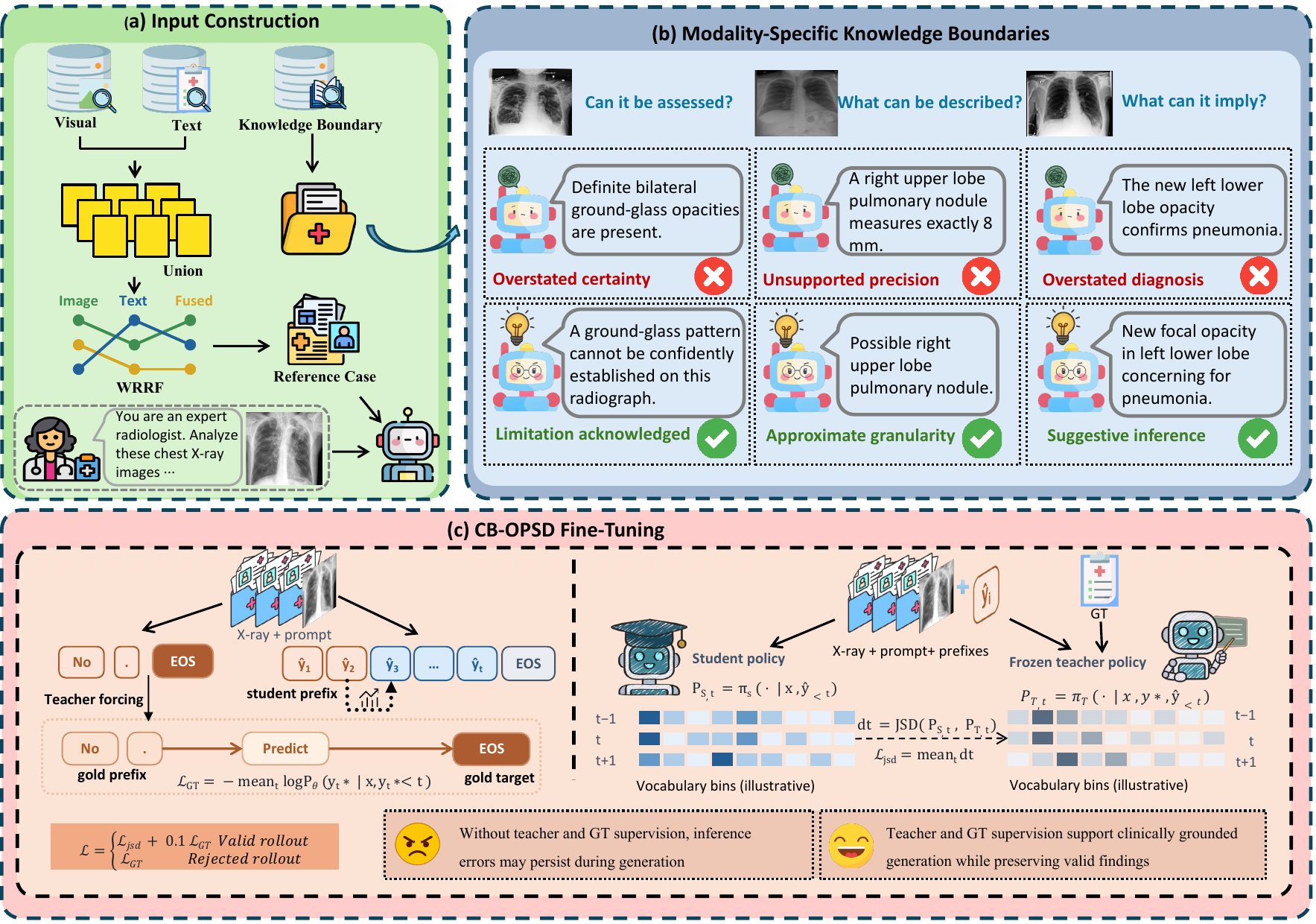}
  \caption{Overview of the proposed KRIOS framework. (a) Input construction integrates multimodal historical case retrieval with modality-specific knowledge boundary guidance. (b) Knowledge boundary rules characterize finding assessability, descriptive granularity, and diagnostic support strength to constrain unsupported clinical inferences. (c) CB-OPSD combines rule-conditioned teacher--student distribution alignment with reference-sequence supervision to improve clinically grounded generation.}
  \label{fig:framework}
\end{figure*}

As illustrated in Fig.~\ref{fig:framework}, we propose KRIOS, a knowledge boundary-aware Med-LVLM that integrates Modality-Specific Knowledge Boundary Rules (MSKB) with Clinical Boundary-Aware On-Policy Self-Distillation (CB-OPSD). Given medical images $\mathcal{I}$ and a task instruction $q$, the framework retrieves relevant historical cases $\hat{\mathcal{E}}$ and modality-specific boundary rules $\hat{\mathcal{R}}$ to construct a clinically informed generation context. The boundary rules characterize finding assessability, descriptive granularity, and diagnostic support strength, guiding the model toward imaging-supported clinical interpretations of the observed findings.

During training, CB-OPSD conditions both the student and frozen teacher on the same retrieved knowledge boundaries, while the teacher additionally accesses the reference response. The student learns through distribution alignment on its own generated trajectories, complemented by reference-sequence supervision. During inference, only the adapted student is used, generating responses under knowledge boundary guidance without accessing the teacher or reference response for the current case.

\subsection{Modality-Specific Knowledge Boundary Rules}
\label{subsec:rules}

Medical imaging interpretation requires distinguishing observable findings from diagnostic conclusions supported by the examination. However, Med-LVLMs may rely on linguistic priors to infer diseases beyond the available visual evidence. To address this limitation, we introduce Modality-Specific Knowledge Boundary Rules that characterize imaging capabilities along three dimensions: finding assessability, descriptive granularity, and diagnostic support strength. These rules provide explicit clinical guidance for constraining unsupported diagnostic inferences.

\noindent\textbf{Knowledge Boundary Representation.}
We construct a modality-specific knowledge boundary bank $\mathcal{B}_m$, where each rule specifies its anatomical scope, target findings or diseases, supporting conditions, and permissible diagnostic conclusions. Unlike conventional medical knowledge that primarily describes clinical associations, our rules characterize the limits of what an imaging examination can reliably observe and infer. Given an input $x=(\mathcal{I},q)$, relevant rules $\hat{\mathcal{R}}(x)\subseteq\mathcal{B}_m$ are retrieved according to the clinical context. For report generation, retrieval is guided by an image-conditioned preliminary report, while VQA directly uses the input question. Medical concepts, aliases, and their assertion status are considered during rule matching, followed by relevance ranking and support-condition filtering. The selected rules are incorporated into the model context to guide subsequent generation and clinical boundary-aware self-distillation. Details on rule construction and selection are provided in \textbf{Appendix A}.

\noindent\textbf{Finding-Level Knowledge Boundaries.}
Finding-level rules specify which imaging features are assessable and the level of detail that can be reliably described. Let $\mathcal{A}_{m,a}$ denote the assessable findings under modality $m$ and anatomical scope $a$, and $\mathcal{D}_{m,a}(f)$ denote the permissible descriptive attributes of finding $f$. For a generated finding claim $z_f$, the corresponding boundary constraints are
\begin{equation}
f\in\mathcal{A}_{m,a},\qquad
\operatorname{Attr}(z_f)\subseteq\mathcal{D}_{m,a}(f),
\label{eq:finding_boundary}
\end{equation}
where $\operatorname{Attr}(z_f)$ represents the attributes expressed in the claim. These constraints distinguish modality-supported descriptions from excessive interpretive detail. Importantly, assessability does not establish the presence of a finding in the current image, and findings outside the retrieved rule coverage are not automatically considered invalid.

\noindent\textbf{Disease-Level Knowledge Boundaries.}
Disease-level rules further regulate diagnostic inference by specifying the supporting imaging findings, their required combinations, and permissible levels of diagnostic certainty. Given candidate findings $\mathcal{F}$ and a diagnostic claim $z_d$ concerning disease $d$, the expressed diagnostic certainty should satisfy
\begin{equation}
\ell(z_d)\preceq
\ell_{m,a}^{\max}(d\mid\mathcal{F},\hat{\mathcal{R}}),
\label{eq:diagnostic_boundary}
\end{equation}
where $\ell(z_d)$ denotes the certainty expressed in the generated claim, and $\ell_{m,a}^{\max}$ represents the maximum diagnostic strength permitted by the available findings and applicable boundary rules. This formulation distinguishes clinically plausible disease associations from conclusions sufficiently supported by the imaging examination. Rather than enforcing these boundaries through deterministic claim rejection, KRIOS incorporates them as clinical guidance during generation and CB-OPSD training, encouraging the model to learn evidence-supported diagnostic reasoning.

\subsection{Clinical Boundary-Aware On-Policy Self-Distillation}
\label{subsec:cb_opsd}

Knowledge boundaries specify the evidential limits of imaging descriptions and diagnostic inferences, but incorporating these rules into generation prompts does not ensure sustained adherence during autoregressive decoding. We therefore develop Clinical Boundary-Aware On-Policy Self-Distillation (CB-OPSD), which integrates modality-specific knowledge boundary guidance with reference-conditioned supervision along the student's own generation trajectories. A complementary reference-sequence objective further anchors learning to clinically relevant information.

\noindent\textbf{Student Rollout and Privileged Teacher.}
Let $p_\theta$ denote the student with trainable LoRA adapters and $p_{\theta_0}$ the same backbone with the adapters disabled. Given the medical images $\mathcal{I}$, task instruction $q$, retrieved historical evidence $\hat{\mathcal{E}}$, and applicable boundary rules $\hat{\mathcal{R}}$, we construct the rule-conditioned input $x_{\mathcal{R}}$ and sample a student response:
\begin{equation}
\begin{aligned}
x_{\mathcal{R}} &=
(\mathcal{I},P(q,\hat{\mathcal{E}},\hat{\mathcal{R}})),\\
\hat{y}_t &\sim
p_\theta(\cdot\mid x_{\mathcal{R}},\hat{y}_{<t}),
\end{aligned}
\label{eq:cb_opsd_rollout}
\end{equation}
where $P$ denotes the generation prompt incorporating historical references and modality-specific boundary guidance. Sampling proceeds without gradients until EOS or the length limit. Following privileged-context on-policy self-distillation~\cite{zhao2026opsd}, both models replay the same student-generated prefix for responses that pass an output check. Their next-token distributions are defined as
\begin{equation}
\begin{aligned}
p_t &= p_\theta(\cdot\mid
x_{\mathcal{R}},\hat{y}_{<t}),\\
q_t &= p_{\theta_0}(\cdot\mid
x_{\mathcal{R}},y^\star,\hat{y}_{<t}),
\end{aligned}
\label{eq:cb_opsd_policies}
\end{equation}
where $y^\star$ denotes the reference response. Both the student and teacher receive identical knowledge boundary rules, while the teacher additionally accesses case-specific reference information. This shared rule-conditioned context enables reference-guided supervision on the student's own trajectories without requiring a separate larger teacher or preconstructed preference pairs. The output check screens malformed responses rather than certifying clinical correctness of the generated response.

\noindent\textbf{On-Policy Distribution Alignment.}
To transfer reference-conditioned supervision under rule-guided generation contexts, we align the student and teacher distributions through the Jensen--Shannon divergence over the full vocabulary. With $m_t=(p_t+q_t)/2$, the token-level divergence is
\begin{equation}
d_t=
\frac{1}{2}D_{\mathrm{KL}}(p_t\|m_t)
+\frac{1}{2}D_{\mathrm{KL}}(q_t\|m_t).
\label{eq:cb_opsd_jsd_token}
\end{equation}
The distillation loss is averaged over all token positions in the accepted student trajectory:
\begin{equation}
\mathcal{L}_{\mathrm{JSD}}
=\frac{1}{T}\sum_{t=1}^{T}d_t.
\label{eq:cb_opsd_jsd}
\end{equation}
This objective provides token-level supervision along the student's own generation trajectory, encouraging clinically grounded predictions under modality-specific boundary guidance. Sampled tokens and teacher distributions remain fixed during loss computation.

\noindent\textbf{Reference-Sequence Anchoring.}
Student-generated prefixes may contain errors or omissions, and distribution alignment on these prefixes cannot replace direct learning from the complete reference response. We therefore retain a complementary reference-sequence cross-entropy objective in a separate teacher-forced pass:
\begin{equation}
\mathcal{L}_{\mathrm{CE}}
=-\frac{1}{T^\star}
\sum_{t=1}^{T^\star}
\log p_\theta(y_t^\star\mid
x_{\mathcal{R}},y_{<t}^\star).
\label{eq:cb_opsd_ce}
\end{equation}
This objective anchors the student to case-specific reference information independently of its sampled trajectory, complementing on-policy supervision and reinforcing reference-supported clinical content. Both sequence objectives include EOS when present.

\noindent\textbf{Joint Objective.}
Let $g$ indicate whether the sampled response passes the output check. The loss for an individual sampled response is
\begin{equation}
\mathcal{L}_{\mathrm{CB\text{-}OPSD}}=
\begin{cases}
\mathcal{L}_{\mathrm{JSD}}
+\lambda_{\mathrm{pass}}\mathcal{L}_{\mathrm{CE}},
& g=1,\\
\lambda_{\mathrm{fail}}\mathcal{L}_{\mathrm{CE}},
& g=0.
\end{cases}
\label{eq:cb_opsd_objective}
\end{equation}
Rejected trajectories do not contribute to distillation but retain reference-sequence supervision. We average the loss over the batch and update only the student adapters, keeping the teacher frozen. At inference, the adapted student generates directly from $x_{\mathcal{R}}$, without access to the reference response or teacher. Training details and prompt templates are provided in \textbf{Appendix B}.

\begin{table*}[!t]
\begingroup
\centering

\caption{Model performance (\%) of different methods on medical report generation. We report ROUGE-L, METEOR, BERTScore-F1, RadGraph F1, and their average (Avg.). The best results are highlighted in bold, while \textcolor[HTML]{C00000}{red}/\textcolor[HTML]{0070C0}{blue} $\Delta$ values indicate improvements and decreases relative to LLaVA-Med-1.5, respectively.}

\label{tab:main_results}
\footnotesize
\setlength{\tabcolsep}{1.5pt}
\renewcommand{\arraystretch}{1.08}
\resizebox{\textwidth}{!}{\begin{tabular}{@{}l|*{4}{rr|}rr|*{4}{rr|}rr@{}}
\toprule
\multirow{3}{*}{\textbf{Model / Method}} & \multicolumn{10}{c|}{\textbf{IU-Xray}} & \multicolumn{10}{c}{\textbf{MIMIC-CXR}} \\
\cmidrule(lr){2-11}\cmidrule(lr){12-21}
& \multicolumn{2}{c|}{ROUGE-L} & \multicolumn{2}{c|}{METEOR} & \multicolumn{2}{c|}{BERTScore} & \multicolumn{2}{c|}{RadGraph} & \multicolumn{2}{c|}{Avg.} & \multicolumn{2}{c|}{ROUGE-L} & \multicolumn{2}{c|}{METEOR} & \multicolumn{2}{c|}{BERTScore} & \multicolumn{2}{c|}{RadGraph} & \multicolumn{2}{c}{Avg.} \\
\cmidrule(lr){2-3}\cmidrule(lr){4-5}\cmidrule(lr){6-7}\cmidrule(lr){8-9}\cmidrule(lr){10-11}\cmidrule(lr){12-13}\cmidrule(lr){14-15}\cmidrule(lr){16-17}\cmidrule(lr){18-19}\cmidrule(lr){20-21}
& \multicolumn{1}{c}{Score} & \multicolumn{1}{c|}{$\Delta$} & \multicolumn{1}{c}{Score} & \multicolumn{1}{c|}{$\Delta$} & \multicolumn{1}{c}{Score} & \multicolumn{1}{c|}{$\Delta$} & \multicolumn{1}{c}{Score} & \multicolumn{1}{c|}{$\Delta$} & \multicolumn{1}{c}{Score} & \multicolumn{1}{c|}{$\Delta$} & \multicolumn{1}{c}{Score} & \multicolumn{1}{c|}{$\Delta$} & \multicolumn{1}{c}{Score} & \multicolumn{1}{c|}{$\Delta$} & \multicolumn{1}{c}{Score} & \multicolumn{1}{c|}{$\Delta$} & \multicolumn{1}{c}{Score} & \multicolumn{1}{c|}{$\Delta$} & \multicolumn{1}{c}{Score} & \multicolumn{1}{c}{$\Delta$} \\
\midrule
\rowcolor[HTML]{F3F3F3}
LLaVA-Med-1.5~\cite{llava-med} & \makebox[2.4em][r]{12.26} & \makebox[3.4em][r]{$\mathit{0.00}$} & \makebox[2.4em][r]{8.21} & \makebox[3.4em][r]{$\mathit{0.00}$} & \makebox[2.4em][r]{49.56} & \makebox[3.4em][r]{$\mathit{0.00}$} & \makebox[2.4em][r]{7.34} & \makebox[3.4em][r]{$\mathit{0.00}$} & \makebox[2.4em][r]{19.34} & \makebox[3.4em][r]{$\mathit{0.00}$} & \makebox[2.4em][r]{13.05} & \makebox[3.4em][r]{$\mathit{0.00}$} & \makebox[2.4em][r]{11.16} & \makebox[3.4em][r]{$\mathit{0.00}$} & \makebox[2.4em][r]{51.32} & \makebox[3.4em][r]{$\mathit{0.00}$} & \makebox[2.4em][r]{2.79} & \makebox[3.4em][r]{$\mathit{0.00}$} & \makebox[2.4em][r]{19.58} & \makebox[3.4em][r]{$\mathit{0.00}$} \\
\midrule
\multicolumn{21}{c}{\textit{\textbf{Decoding-based hallucination mitigation methods}}} \\
\midrule
Greedy~\cite{Greedy} & \makebox[2.4em][r]{15.38} & \makebox[3.4em][r]{\textcolor[HTML]{C00000}{$\mathit{+3.12}$}} & \makebox[2.4em][r]{12.69} & \makebox[3.4em][r]{\textcolor[HTML]{C00000}{$\mathit{+4.48}$}} & \makebox[2.4em][r]{55.63} & \makebox[3.4em][r]{\textcolor[HTML]{C00000}{$\mathit{+6.07}$}} & \makebox[2.4em][r]{7.08} & \makebox[3.4em][r]{\textcolor[HTML]{0070C0}{$\mathit{-0.26}$}} & \makebox[2.4em][r]{22.70} & \makebox[3.4em][r]{\textcolor[HTML]{C00000}{$\mathit{+3.36}$}} & \makebox[2.4em][r]{14.26} & \makebox[3.4em][r]{\textcolor[HTML]{C00000}{$\mathit{+1.21}$}} & \makebox[2.4em][r]{14.19} & \makebox[3.4em][r]{\textcolor[HTML]{C00000}{$\mathit{+3.03}$}} & \makebox[2.4em][r]{54.45} & \makebox[3.4em][r]{\textcolor[HTML]{C00000}{$\mathit{+3.13}$}} & \makebox[2.4em][r]{5.31} & \makebox[3.4em][r]{\textcolor[HTML]{C00000}{$\mathit{+2.52}$}} & \makebox[2.4em][r]{22.05} & \makebox[3.4em][r]{\textcolor[HTML]{C00000}{$\mathit{+2.47}$}} \\
Beam Search~\cite{BeamSearch} & \makebox[2.4em][r]{16.21} & \makebox[3.4em][r]{\textcolor[HTML]{C00000}{$\mathit{+3.95}$}} & \makebox[2.4em][r]{13.17} & \makebox[3.4em][r]{\textcolor[HTML]{C00000}{$\mathit{+4.96}$}} & \makebox[2.4em][r]{54.39} & \makebox[3.4em][r]{\textcolor[HTML]{C00000}{$\mathit{+4.83}$}} & \makebox[2.4em][r]{7.71} & \makebox[3.4em][r]{\textcolor[HTML]{C00000}{$\mathit{+0.37}$}} & \makebox[2.4em][r]{22.87} & \makebox[3.4em][r]{\textcolor[HTML]{C00000}{$\mathit{+3.53}$}} & \makebox[2.4em][r]{14.74} & \makebox[3.4em][r]{\textcolor[HTML]{C00000}{$\mathit{+1.69}$}} & \makebox[2.4em][r]{14.43} & \makebox[3.4em][r]{\textcolor[HTML]{C00000}{$\mathit{+3.27}$}} & \makebox[2.4em][r]{53.51} & \makebox[3.4em][r]{\textcolor[HTML]{C00000}{$\mathit{+2.19}$}} & \makebox[2.4em][r]{5.98} & \makebox[3.4em][r]{\textcolor[HTML]{C00000}{$\mathit{+3.19}$}} & \makebox[2.4em][r]{22.17} & \makebox[3.4em][r]{\textcolor[HTML]{C00000}{$\mathit{+2.59}$}} \\
DoLa~\cite{DoLa} & \makebox[2.4em][r]{15.82} & \makebox[3.4em][r]{\textcolor[HTML]{C00000}{$\mathit{+3.56}$}} & \makebox[2.4em][r]{12.72} & \makebox[3.4em][r]{\textcolor[HTML]{C00000}{$\mathit{+4.51}$}} & \makebox[2.4em][r]{55.69} & \makebox[3.4em][r]{\textcolor[HTML]{C00000}{$\mathit{+6.13}$}} & \makebox[2.4em][r]{7.24} & \makebox[3.4em][r]{\textcolor[HTML]{0070C0}{$\mathit{-0.10}$}} & \makebox[2.4em][r]{22.87} & \makebox[3.4em][r]{\textcolor[HTML]{C00000}{$\mathit{+3.53}$}} & \makebox[2.4em][r]{14.89} & \makebox[3.4em][r]{\textcolor[HTML]{C00000}{$\mathit{+1.84}$}} & \makebox[2.4em][r]{14.81} & \makebox[3.4em][r]{\textcolor[HTML]{C00000}{$\mathit{+3.65}$}} & \makebox[2.4em][r]{56.76} & \makebox[3.4em][r]{\textcolor[HTML]{C00000}{$\mathit{+5.44}$}} & \makebox[2.4em][r]{7.20} & \makebox[3.4em][r]{\textcolor[HTML]{C00000}{$\mathit{+4.41}$}} & \makebox[2.4em][r]{23.42} & \makebox[3.4em][r]{\textcolor[HTML]{C00000}{$\mathit{+3.84}$}} \\
OPERA~\cite{Opera} & \makebox[2.4em][r]{14.70} & \makebox[3.4em][r]{\textcolor[HTML]{C00000}{$\mathit{+2.44}$}} & \makebox[2.4em][r]{12.01} & \makebox[3.4em][r]{\textcolor[HTML]{C00000}{$\mathit{+3.80}$}} & \makebox[2.4em][r]{52.79} & \makebox[3.4em][r]{\textcolor[HTML]{C00000}{$\mathit{+3.23}$}} & \makebox[2.4em][r]{7.39} & \makebox[3.4em][r]{\textcolor[HTML]{C00000}{$\mathit{+0.05}$}} & \makebox[2.4em][r]{21.72} & \makebox[3.4em][r]{\textcolor[HTML]{C00000}{$\mathit{+2.38}$}} & \makebox[2.4em][r]{12.52} & \makebox[3.4em][r]{\textcolor[HTML]{0070C0}{$\mathit{-0.53}$}} & \makebox[2.4em][r]{13.72} & \makebox[3.4em][r]{\textcolor[HTML]{C00000}{$\mathit{+2.56}$}} & \makebox[2.4em][r]{51.68} & \makebox[3.4em][r]{\textcolor[HTML]{C00000}{$\mathit{+0.36}$}} & \makebox[2.4em][r]{4.90} & \makebox[3.4em][r]{\textcolor[HTML]{C00000}{$\mathit{+2.11}$}} & \makebox[2.4em][r]{20.71} & \makebox[3.4em][r]{\textcolor[HTML]{C00000}{$\mathit{+1.13}$}} \\
VCD~\cite{VCD} & \makebox[2.4em][r]{14.14} & \makebox[3.4em][r]{\textcolor[HTML]{C00000}{$\mathit{+1.88}$}} & \makebox[2.4em][r]{11.59} & \makebox[3.4em][r]{\textcolor[HTML]{C00000}{$\mathit{+3.38}$}} & \makebox[2.4em][r]{54.25} & \makebox[3.4em][r]{\textcolor[HTML]{C00000}{$\mathit{+4.69}$}} & \makebox[2.4em][r]{6.56} & \makebox[3.4em][r]{\textcolor[HTML]{0070C0}{$\mathit{-0.78}$}} & \makebox[2.4em][r]{21.64} & \makebox[3.4em][r]{\textcolor[HTML]{C00000}{$\mathit{+2.30}$}} & \makebox[2.4em][r]{12.30} & \makebox[3.4em][r]{\textcolor[HTML]{0070C0}{$\mathit{-0.75}$}} & \makebox[2.4em][r]{13.38} & \makebox[3.4em][r]{\textcolor[HTML]{C00000}{$\mathit{+2.22}$}} & \makebox[2.4em][r]{52.06} & \makebox[3.4em][r]{\textcolor[HTML]{C00000}{$\mathit{+0.74}$}} & \makebox[2.4em][r]{4.50} & \makebox[3.4em][r]{\textcolor[HTML]{C00000}{$\mathit{+1.71}$}} & \makebox[2.4em][r]{20.56} & \makebox[3.4em][r]{\textcolor[HTML]{C00000}{$\mathit{+0.98}$}} \\
\midrule
\multicolumn{21}{c}{\textit{\textbf{Multimodal RAG-based methods}}} \\
\midrule
MedDr~\cite{meddr} & \makebox[2.4em][r]{16.45} & \makebox[3.4em][r]{\textcolor[HTML]{C00000}{$\mathit{+4.19}$}} & \makebox[2.4em][r]{13.50} & \makebox[3.4em][r]{\textcolor[HTML]{C00000}{$\mathit{+5.29}$}} & \makebox[2.4em][r]{60.94} & \makebox[3.4em][r]{\textcolor[HTML]{C00000}{$\mathit{+11.38}$}} & \makebox[2.4em][r]{18.10} & \makebox[3.4em][r]{\textcolor[HTML]{C00000}{$\mathit{+10.76}$}} & \makebox[2.4em][r]{27.25} & \makebox[3.4em][r]{\textcolor[HTML]{C00000}{$\mathit{+7.91}$}} & \makebox[2.4em][r]{15.72} & \makebox[3.4em][r]{\textcolor[HTML]{C00000}{$\mathit{+2.67}$}} & \makebox[2.4em][r]{16.77} & \makebox[3.4em][r]{\textcolor[HTML]{C00000}{$\mathit{+5.61}$}} & \makebox[2.4em][r]{57.01} & \makebox[3.4em][r]{\textcolor[HTML]{C00000}{$\mathit{+5.69}$}} & \makebox[2.4em][r]{7.69} & \makebox[3.4em][r]{\textcolor[HTML]{C00000}{$\mathit{+4.90}$}} & \makebox[2.4em][r]{24.30} & \makebox[3.4em][r]{\textcolor[HTML]{C00000}{$\mathit{+4.72}$}} \\
RULE~\cite{rule} & \makebox[2.4em][r]{23.16} & \makebox[3.4em][r]{\textcolor[HTML]{C00000}{$\mathit{+10.90}$}} & \makebox[2.4em][r]{27.99} & \makebox[3.4em][r]{\textcolor[HTML]{C00000}{$\mathit{+19.78}$}} & \makebox[2.4em][r]{63.36} & \makebox[3.4em][r]{\textcolor[HTML]{C00000}{$\mathit{+13.80}$}} & \makebox[2.4em][r]{21.83} & \makebox[3.4em][r]{\textcolor[HTML]{C00000}{$\mathit{+14.49}$}} & \makebox[2.4em][r]{34.09} & \makebox[3.4em][r]{\textcolor[HTML]{C00000}{$\mathit{+14.75}$}} & \makebox[2.4em][r]{15.96} & \makebox[3.4em][r]{\textcolor[HTML]{C00000}{$\mathit{+2.91}$}} & \makebox[2.4em][r]{17.42} & \makebox[3.4em][r]{\textcolor[HTML]{C00000}{$\mathit{+6.26}$}} & \makebox[2.4em][r]{58.83} & \makebox[3.4em][r]{\textcolor[HTML]{C00000}{$\mathit{+7.51}$}} & \makebox[2.4em][r]{9.07} & \makebox[3.4em][r]{\textcolor[HTML]{C00000}{$\mathit{+6.28}$}} & \makebox[2.4em][r]{25.32} & \makebox[3.4em][r]{\textcolor[HTML]{C00000}{$\mathit{+5.74}$}} \\
MMed-RAG~\cite{MMedRAG} & \makebox[2.4em][r]{\textbf{25.59}} & \makebox[3.4em][r]{\textcolor[HTML]{C00000}{$\mathit{+13.33}$}} & \makebox[2.4em][r]{32.43} & \makebox[3.4em][r]{\textcolor[HTML]{C00000}{$\mathit{+24.22}$}} & \makebox[2.4em][r]{64.84} & \makebox[3.4em][r]{\textcolor[HTML]{C00000}{$\mathit{+15.28}$}} & \makebox[2.4em][r]{18.70} & \makebox[3.4em][r]{\textcolor[HTML]{C00000}{$\mathit{+11.36}$}} & \makebox[2.4em][r]{35.39} & \makebox[3.4em][r]{\textcolor[HTML]{C00000}{$\mathit{+16.05}$}} & \makebox[2.4em][r]{12.34} & \makebox[3.4em][r]{\textcolor[HTML]{0070C0}{$\mathit{-0.71}$}} & \makebox[2.4em][r]{20.47} & \makebox[3.4em][r]{\textcolor[HTML]{C00000}{$\mathit{+9.31}$}} & \makebox[2.4em][r]{57.06} & \makebox[3.4em][r]{\textcolor[HTML]{C00000}{$\mathit{+5.74}$}} & \makebox[2.4em][r]{6.63} & \makebox[3.4em][r]{\textcolor[HTML]{C00000}{$\mathit{+3.84}$}} & \makebox[2.4em][r]{24.13} & \makebox[3.4em][r]{\textcolor[HTML]{C00000}{$\mathit{+4.55}$}} \\
\midrule
\rowcolor[HTML]{FCEFE6}
\textbf{Ours} & \makebox[2.4em][r]{25.13} & \makebox[3.4em][r]{\textcolor[HTML]{C00000}{$\mathit{+12.87}$}} & \makebox[2.4em][r]{\textbf{34.40}} & \makebox[3.4em][r]{\textcolor[HTML]{C00000}{$\mathit{+26.19}$}} & \makebox[2.4em][r]{\textbf{67.88}} & \makebox[3.4em][r]{\textcolor[HTML]{C00000}{$\mathit{+18.32}$}} & \makebox[2.4em][r]{\textbf{22.93}} & \makebox[3.4em][r]{\textcolor[HTML]{C00000}{$\mathit{+15.59}$}} & \makebox[2.4em][r]{\textbf{37.59}} & \makebox[3.4em][r]{\textcolor[HTML]{C00000}{$\mathit{+18.25}$}} & \makebox[2.4em][r]{\textbf{20.89}} & \makebox[3.4em][r]{\textcolor[HTML]{C00000}{$\mathit{+7.84}$}} & \makebox[2.4em][r]{\textbf{24.21}} & \makebox[3.4em][r]{\textcolor[HTML]{C00000}{$\mathit{+13.05}$}} & \makebox[2.4em][r]{\textbf{64.50}} & \makebox[3.4em][r]{\textcolor[HTML]{C00000}{$\mathit{+13.18}$}} & \makebox[2.4em][r]{\textbf{12.59}} & \makebox[3.4em][r]{\textcolor[HTML]{C00000}{$\mathit{+9.80}$}} & \makebox[2.4em][r]{\textbf{30.55}} & \makebox[3.4em][r]{\textcolor[HTML]{C00000}{$\mathit{+10.97}$}} \\
\bottomrule
\end{tabular}}
\endgroup
\end{table*}

\section{Experiments}
\label{sec:experiments}

\begin{table*}[!t]
\begingroup
\centering

\caption{Model performance (\%) of different methods on medical VQA. We report accuracy, precision, recall, F1 score, and their average (Avg.). The best results are highlighted in bold, while \textcolor[HTML]{C00000}{red}/\textcolor[HTML]{0070C0}{blue} $\Delta$ values indicate improvements and decreases relative to LLaVA-Med-1.5.}

\label{tab:vqa_test4470}
\footnotesize
\setlength{\tabcolsep}{1.5pt}
\renewcommand{\arraystretch}{1.08}
\resizebox{\textwidth}{!}{\begin{tabular}{@{}l|*{4}{rr|}rr|*{4}{rr|}rr@{}}
\toprule
\multirow{3}{*}{\textbf{Model / Method}} & \multicolumn{10}{c|}{\textbf{IU-Xray}} & \multicolumn{10}{c}{\textbf{MIMIC-CXR}} \\
\cmidrule(lr){2-11}\cmidrule(lr){12-21}
& \multicolumn{2}{c|}{Acc.} & \multicolumn{2}{c|}{Precision} & \multicolumn{2}{c|}{Recall} & \multicolumn{2}{c|}{F1} & \multicolumn{2}{c|}{Avg.} & \multicolumn{2}{c|}{Acc.} & \multicolumn{2}{c|}{Precision} & \multicolumn{2}{c|}{Recall} & \multicolumn{2}{c|}{F1} & \multicolumn{2}{c}{Avg.} \\
\cmidrule(lr){2-3}\cmidrule(lr){4-5}\cmidrule(lr){6-7}\cmidrule(lr){8-9}\cmidrule(lr){10-11}\cmidrule(lr){12-13}\cmidrule(lr){14-15}\cmidrule(lr){16-17}\cmidrule(lr){18-19}\cmidrule(lr){20-21}
& \multicolumn{1}{c}{Score} & \multicolumn{1}{c|}{$\Delta$} & \multicolumn{1}{c}{Score} & \multicolumn{1}{c|}{$\Delta$} & \multicolumn{1}{c}{Score} & \multicolumn{1}{c|}{$\Delta$} & \multicolumn{1}{c}{Score} & \multicolumn{1}{c|}{$\Delta$} & \multicolumn{1}{c}{Score} & \multicolumn{1}{c|}{$\Delta$} & \multicolumn{1}{c}{Score} & \multicolumn{1}{c|}{$\Delta$} & \multicolumn{1}{c}{Score} & \multicolumn{1}{c|}{$\Delta$} & \multicolumn{1}{c}{Score} & \multicolumn{1}{c|}{$\Delta$} & \multicolumn{1}{c}{Score} & \multicolumn{1}{c|}{$\Delta$} & \multicolumn{1}{c}{Score} & \multicolumn{1}{c}{$\Delta$} \\
\midrule
LLaVA-Med-1.5~\cite{llava-med} & \makebox[2.4em][r]{85.09} & \makebox[3.4em][r]{$\mathit{0.00}$} & \makebox[2.4em][r]{81.02} & \makebox[3.4em][r]{$\mathit{0.00}$} & \makebox[2.4em][r]{82.50} & \makebox[3.4em][r]{$\mathit{0.00}$} & \makebox[2.4em][r]{81.69} & \makebox[3.4em][r]{$\mathit{0.00}$} & \makebox[2.4em][r]{82.58} & \makebox[3.4em][r]{$\mathit{0.00}$} & \makebox[2.4em][r]{77.84} & \makebox[3.4em][r]{$\mathit{0.00}$} & \makebox[2.4em][r]{81.75} & \makebox[3.4em][r]{$\mathit{0.00}$} & \makebox[2.4em][r]{73.08} & \makebox[3.4em][r]{$\mathit{0.00}$} & \makebox[2.4em][r]{74.09} & \makebox[3.4em][r]{$\mathit{0.00}$} & \makebox[2.4em][r]{76.69} & \makebox[3.4em][r]{$\mathit{0.00}$} \\
\midrule
\multicolumn{21}{c}{\textit{\textbf{Decoding-based hallucination mitigation methods}}} \\
\midrule
Greedy~\cite{Greedy} & \makebox[2.4em][r]{64.09} & \makebox[3.4em][r]{\textcolor[HTML]{0070C0}{$\mathit{-21.00}$}} & \makebox[2.4em][r]{69.28} & \makebox[3.4em][r]{\textcolor[HTML]{0070C0}{$\mathit{-11.74}$}} & \makebox[2.4em][r]{73.30} & \makebox[3.4em][r]{\textcolor[HTML]{0070C0}{$\mathit{-9.20}$}} & \makebox[2.4em][r]{63.50} & \makebox[3.4em][r]{\textcolor[HTML]{0070C0}{$\mathit{-18.19}$}} & \makebox[2.4em][r]{67.54} & \makebox[3.4em][r]{\textcolor[HTML]{0070C0}{$\mathit{-15.04}$}} & \makebox[2.4em][r]{75.34} & \makebox[3.4em][r]{\textcolor[HTML]{0070C0}{$\mathit{-2.50}$}} & \makebox[2.4em][r]{83.68} & \makebox[3.4em][r]{\textcolor[HTML]{C00000}{$\mathit{+1.93}$}} & \makebox[2.4em][r]{72.26} & \makebox[3.4em][r]{\textcolor[HTML]{0070C0}{$\mathit{-0.82}$}} & \makebox[2.4em][r]{77.01} & \makebox[3.4em][r]{\textcolor[HTML]{C00000}{$\mathit{+2.92}$}} & \makebox[2.4em][r]{77.07} & \makebox[3.4em][r]{\textcolor[HTML]{C00000}{$\mathit{+0.38}$}} \\
Beam Search~\cite{BeamSearch} & \makebox[2.4em][r]{78.38} & \makebox[3.4em][r]{\textcolor[HTML]{0070C0}{$\mathit{-6.71}$}} & \makebox[2.4em][r]{74.34} & \makebox[3.4em][r]{\textcolor[HTML]{0070C0}{$\mathit{-6.68}$}} & \makebox[2.4em][r]{78.76} & \makebox[3.4em][r]{\textcolor[HTML]{0070C0}{$\mathit{-3.74}$}} & \makebox[2.4em][r]{75.42} & \makebox[3.4em][r]{\textcolor[HTML]{0070C0}{$\mathit{-6.27}$}} & \makebox[2.4em][r]{76.73} & \makebox[3.4em][r]{\textcolor[HTML]{0070C0}{$\mathit{-5.85}$}} & \makebox[2.4em][r]{75.93} & \makebox[3.4em][r]{\textcolor[HTML]{0070C0}{$\mathit{-1.91}$}} & \makebox[2.4em][r]{79.71} & \makebox[3.4em][r]{\textcolor[HTML]{0070C0}{$\mathit{-2.04}$}} & \makebox[2.4em][r]{75.04} & \makebox[3.4em][r]{\textcolor[HTML]{C00000}{$\mathit{+1.96}$}} & \makebox[2.4em][r]{77.25} & \makebox[3.4em][r]{\textcolor[HTML]{C00000}{$\mathit{+3.16}$}} & \makebox[2.4em][r]{76.98} & \makebox[3.4em][r]{\textcolor[HTML]{C00000}{$\mathit{+0.29}$}} \\
DoLa~\cite{DoLa} & \makebox[2.4em][r]{64.55} & \makebox[3.4em][r]{\textcolor[HTML]{0070C0}{$\mathit{-20.54}$}} & \makebox[2.4em][r]{69.55} & \makebox[3.4em][r]{\textcolor[HTML]{0070C0}{$\mathit{-11.47}$}} & \makebox[2.4em][r]{73.56} & \makebox[3.4em][r]{\textcolor[HTML]{0070C0}{$\mathit{-8.94}$}} & \makebox[2.4em][r]{64.06} & \makebox[3.4em][r]{\textcolor[HTML]{0070C0}{$\mathit{-17.63}$}} & \makebox[2.4em][r]{67.93} & \makebox[3.4em][r]{\textcolor[HTML]{0070C0}{$\mathit{-14.65}$}} & \makebox[2.4em][r]{75.30} & \makebox[3.4em][r]{\textcolor[HTML]{0070C0}{$\mathit{-2.54}$}} & \makebox[2.4em][r]{\textbf{83.73}} & \makebox[3.4em][r]{\textcolor[HTML]{C00000}{$\mathit{+1.98}$}} & \makebox[2.4em][r]{72.28} & \makebox[3.4em][r]{\textcolor[HTML]{0070C0}{$\mathit{-0.80}$}} & \makebox[2.4em][r]{77.08} & \makebox[3.4em][r]{\textcolor[HTML]{C00000}{$\mathit{+2.99}$}} & \makebox[2.4em][r]{77.10} & \makebox[3.4em][r]{\textcolor[HTML]{C00000}{$\mathit{+0.41}$}} \\
OPERA~\cite{Opera} & \makebox[2.4em][r]{77.97} & \makebox[3.4em][r]{\textcolor[HTML]{0070C0}{$\mathit{-7.12}$}} & \makebox[2.4em][r]{74.08} & \makebox[3.4em][r]{\textcolor[HTML]{0070C0}{$\mathit{-6.94}$}} & \makebox[2.4em][r]{78.65} & \makebox[3.4em][r]{\textcolor[HTML]{0070C0}{$\mathit{-3.85}$}} & \makebox[2.4em][r]{75.10} & \makebox[3.4em][r]{\textcolor[HTML]{0070C0}{$\mathit{-6.59}$}} & \makebox[2.4em][r]{76.45} & \makebox[3.4em][r]{\textcolor[HTML]{0070C0}{$\mathit{-6.13}$}} & \makebox[2.4em][r]{75.42} & \makebox[3.4em][r]{\textcolor[HTML]{0070C0}{$\mathit{-2.42}$}} & \makebox[2.4em][r]{79.90} & \makebox[3.4em][r]{\textcolor[HTML]{0070C0}{$\mathit{-1.85}$}} & \makebox[2.4em][r]{74.43} & \makebox[3.4em][r]{\textcolor[HTML]{C00000}{$\mathit{+1.35}$}} & \makebox[2.4em][r]{77.03} & \makebox[3.4em][r]{\textcolor[HTML]{C00000}{$\mathit{+2.94}$}} & \makebox[2.4em][r]{76.70} & \makebox[3.4em][r]{\textcolor[HTML]{C00000}{$\mathit{+0.01}$}} \\
VCD~\cite{VCD} & \makebox[2.4em][r]{63.78} & \makebox[3.4em][r]{\textcolor[HTML]{0070C0}{$\mathit{-21.31}$}} & \makebox[2.4em][r]{69.20} & \makebox[3.4em][r]{\textcolor[HTML]{0070C0}{$\mathit{-11.82}$}} & \makebox[2.4em][r]{73.14} & \makebox[3.4em][r]{\textcolor[HTML]{0070C0}{$\mathit{-9.36}$}} & \makebox[2.4em][r]{63.21} & \makebox[3.4em][r]{\textcolor[HTML]{0070C0}{$\mathit{-18.48}$}} & \makebox[2.4em][r]{67.33} & \makebox[3.4em][r]{\textcolor[HTML]{0070C0}{$\mathit{-15.25}$}} & \makebox[2.4em][r]{76.17} & \makebox[3.4em][r]{\textcolor[HTML]{0070C0}{$\mathit{-1.67}$}} & \makebox[2.4em][r]{82.96} & \makebox[3.4em][r]{\textcolor[HTML]{C00000}{$\mathit{+1.21}$}} & \makebox[2.4em][r]{73.45} & \makebox[3.4em][r]{\textcolor[HTML]{C00000}{$\mathit{+0.37}$}} & \makebox[2.4em][r]{77.58} & \makebox[3.4em][r]{\textcolor[HTML]{C00000}{$\mathit{+3.49}$}} & \makebox[2.4em][r]{77.54} & \makebox[3.4em][r]{\textcolor[HTML]{C00000}{$\mathit{+0.85}$}} \\
\midrule
\multicolumn{21}{c}{\textit{\textbf{Multimodal RAG-based methods}}} \\
\midrule
MedDr \citep{meddr} & \makebox[2.4em][r]{86.89} & \makebox[3.4em][r]{\textcolor[HTML]{C00000}{$\mathit{+1.80}$}} & \makebox[2.4em][r]{84.06} & \makebox[3.4em][r]{\textcolor[HTML]{C00000}{$\mathit{+3.04}$}} & \makebox[2.4em][r]{82.51} & \makebox[3.4em][r]{\textcolor[HTML]{C00000}{$\mathit{+0.01}$}} & \makebox[2.4em][r]{83.23} & \makebox[3.4em][r]{\textcolor[HTML]{C00000}{$\mathit{+1.54}$}} & \makebox[2.4em][r]{84.17} & \makebox[3.4em][r]{\textcolor[HTML]{C00000}{$\mathit{+1.59}$}} & \makebox[2.4em][r]{67.43} & \makebox[3.4em][r]{\textcolor[HTML]{0070C0}{$\mathit{-10.41}$}} & \makebox[2.4em][r]{74.01} & \makebox[3.4em][r]{\textcolor[HTML]{0070C0}{$\mathit{-7.74}$}} & \makebox[2.4em][r]{68.39} & \makebox[3.4em][r]{\textcolor[HTML]{0070C0}{$\mathit{-4.69}$}} & \makebox[2.4em][r]{69.95} & \makebox[3.4em][r]{\textcolor[HTML]{0070C0}{$\mathit{-4.14}$}} & \makebox[2.4em][r]{69.95} & \makebox[3.4em][r]{\textcolor[HTML]{0070C0}{$\mathit{-6.74}$}} \\
RULE~\cite{rule} & \makebox[2.4em][r]{86.68} & \makebox[3.4em][r]{\textcolor[HTML]{C00000}{$\mathit{+1.59}$}} & \makebox[2.4em][r]{\textbf{88.63}} & \makebox[3.4em][r]{\textcolor[HTML]{C00000}{$\mathit{+7.61}$}} & \makebox[2.4em][r]{77.82} & \makebox[3.4em][r]{\textcolor[HTML]{0070C0}{$\mathit{-4.68}$}} & \makebox[2.4em][r]{81.30} & \makebox[3.4em][r]{\textcolor[HTML]{0070C0}{$\mathit{-0.39}$}} & \makebox[2.4em][r]{83.61} & \makebox[3.4em][r]{\textcolor[HTML]{C00000}{$\mathit{+1.03}$}} & \makebox[2.4em][r]{53.14} & \makebox[3.4em][r]{\textcolor[HTML]{0070C0}{$\mathit{-24.70}$}} & \makebox[2.4em][r]{66.33} & \makebox[3.4em][r]{\textcolor[HTML]{0070C0}{$\mathit{-15.42}$}} & \makebox[2.4em][r]{59.47} & \makebox[3.4em][r]{\textcolor[HTML]{0070C0}{$\mathit{-13.61}$}} & \makebox[2.4em][r]{52.65} & \makebox[3.4em][r]{\textcolor[HTML]{0070C0}{$\mathit{-21.44}$}} & \makebox[2.4em][r]{57.90} & \makebox[3.4em][r]{\textcolor[HTML]{0070C0}{$\mathit{-18.79}$}} \\
MMed-RAG~\cite{MMedRAG} & \makebox[2.4em][r]{89.09} & \makebox[3.4em][r]{\textcolor[HTML]{C00000}{$\mathit{+4.00}$}} & \makebox[2.4em][r]{87.24} & \makebox[3.4em][r]{\textcolor[HTML]{C00000}{$\mathit{+6.22}$}} & \makebox[2.4em][r]{84.78} & \makebox[3.4em][r]{\textcolor[HTML]{C00000}{$\mathit{+2.28}$}} & \makebox[2.4em][r]{85.89} & \makebox[3.4em][r]{\textcolor[HTML]{C00000}{$\mathit{+4.20}$}} & \makebox[2.4em][r]{86.75} & \makebox[3.4em][r]{\textcolor[HTML]{C00000}{$\mathit{+4.17}$}} & \makebox[2.4em][r]{70.57} & \makebox[3.4em][r]{\textcolor[HTML]{0070C0}{$\mathit{-7.27}$}} & \makebox[2.4em][r]{75.11} & \makebox[3.4em][r]{\textcolor[HTML]{0070C0}{$\mathit{-6.64}$}} & \makebox[2.4em][r]{72.31} & \makebox[3.4em][r]{\textcolor[HTML]{0070C0}{$\mathit{-0.77}$}} & \makebox[2.4em][r]{71.95} & \makebox[3.4em][r]{\textcolor[HTML]{0070C0}{$\mathit{-2.14}$}} & \makebox[2.4em][r]{72.49} & \makebox[3.4em][r]{\textcolor[HTML]{0070C0}{$\mathit{-4.20}$}} \\
\midrule
\rowcolor[HTML]{FCEFE6}
\textbf{Ours} & \makebox[2.4em][r]{\textbf{91.14}} & \makebox[3.4em][r]{\textcolor[HTML]{C00000}{$\mathit{+6.05}$}} & \makebox[2.4em][r]{88.54} & \makebox[3.4em][r]{\textcolor[HTML]{C00000}{$\mathit{+7.52}$}} & \makebox[2.4em][r]{\textbf{89.46}} & \makebox[3.4em][r]{\textcolor[HTML]{C00000}{$\mathit{+6.96}$}} & \makebox[2.4em][r]{\textbf{88.98}} & \makebox[3.4em][r]{\textcolor[HTML]{C00000}{$\mathit{+7.29}$}} & \makebox[2.4em][r]{\textbf{89.53}} & \makebox[3.4em][r]{\textcolor[HTML]{C00000}{$\mathit{+6.95}$}} & \makebox[2.4em][r]{\textbf{80.66}} & \makebox[3.4em][r]{\textcolor[HTML]{C00000}{$\mathit{+2.82}$}} & \makebox[2.4em][r]{81.20} & \makebox[3.4em][r]{\textcolor[HTML]{0070C0}{$\mathit{-0.55}$}} & \makebox[2.4em][r]{\textbf{82.06}} & \makebox[3.4em][r]{\textcolor[HTML]{C00000}{$\mathit{+8.98}$}} & \makebox[2.4em][r]{\textbf{80.75}} & \makebox[3.4em][r]{\textcolor[HTML]{C00000}{$\mathit{+6.66}$}} & \makebox[2.4em][r]{\textbf{81.17}} & \makebox[3.4em][r]{\textcolor[HTML]{C00000}{$\mathit{+4.48}$}} \\
\bottomrule
\end{tabular}}
\endgroup
\end{table*}

\subsection{Datasets}
Following the MMed-RAG benchmark~\cite{MMedRAG}, we conduct medical report generation and VQA experiments on IU-Xray~\cite{iuxray} and MIMIC-CXR~\cite{mimic}. For report generation, we evaluate 590 and 700 test cases from the two datasets, respectively. For VQA, we identified several issues in the original benchmark, including missing contextual information, question--answer inconsistencies, and ambiguous or unreliable ground-truth annotations. After excluding potentially problematic samples, we retained 1,952 IU-Xray and 2,518 MIMIC-CXR questions for evaluation. Detailed screening criteria, the screening procedure, and representative error cases are provided in \textbf{Appendix C}. The training and validation sets comprise 624 and 77 examples for report generation, and 4,372 and 277 examples for VQA, respectively.

\subsection{Implementation Details}
We train separate adapters for report generation and VQA on LLaVA-Med-1.5~\cite{llava-med}. LoRA uses rank 8 and scaling parameter $\alpha=16$. We use AdamW with learning rates of $2\times10^{-6}$ for report generation and $10^{-6}$ for VQA. Rollouts use a temperature of 0.7 and nucleus sampling with $p=0.9$. The gold-sequence loss weights are $\lambda_{\mathrm{pass}}=0.1$ and $\lambda_{\mathrm{fail}}=1$. We evaluate the report adapter at step 125, selected using equal-weight validation METEOR across the two datasets with per-dataset validity and regression checks. For VQA, we evaluate the step-900 adapter selected by the offline validation procedure.
For both tasks, historical case retrieval uses Top-$k=5$ on IU-Xray and Top-$k=3$ on MIMIC-CXR. Knowledge-boundary retrieval is guided by MedGemma-generated preliminary reports for report generation and by the input questions for VQA.

\begin{figure*}[!t]
  \centering
  \includegraphics[width=.90\textwidth,trim=0 1bp 0 13bp,clip]{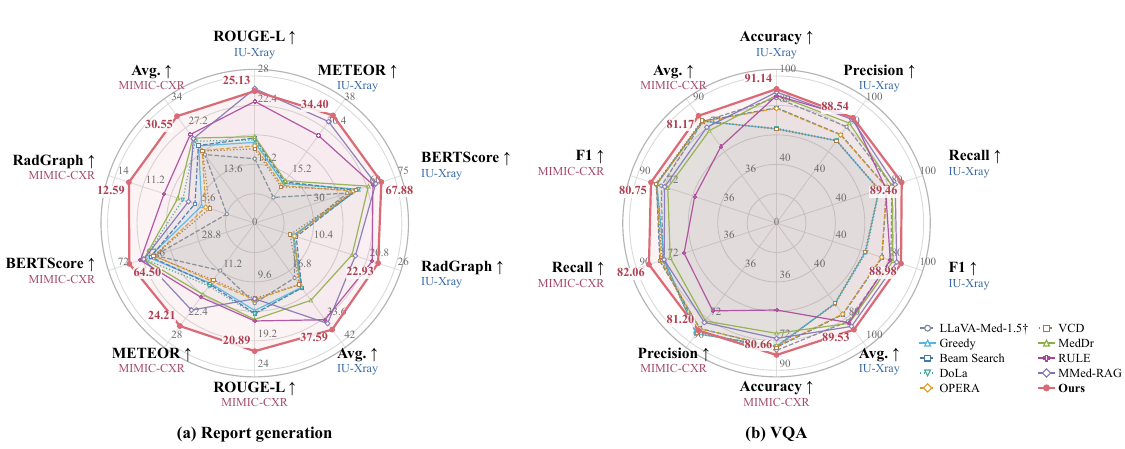}
  \caption{Visual comparison of model performance on IU-Xray and MIMIC-CXR for (a) report generation and (b) VQA.}
  \label{fig:radar_comparison}
\end{figure*}

\subsection{Evaluation Metrics}
To comprehensively evaluate model performance, we employ automatic metrics and LLM-based clinical evaluation. For report generation, ROUGE-L and METEOR measure lexical similarity, BERTScore-F1 assesses semantic similarity, and RadGraph-F1 evaluates clinical entity-relation consistency. For VQA, we report accuracy, macro-averaged precision, recall, and F1. Detailed evaluation protocols for both prediction tasks are provided in \textbf{Appendix D.1}.

For clinical evaluation, we employ Claude Sonnet 5.5 as an LLM judge to assess generated reports across four dimensions: Factual Accuracy (FA) for clinical correctness, Clinical Completeness (CC) for coverage of significant findings, Clinical Evidence Grounding (CEG) for reference-supported claims, and Diagnostic Consistency (DC) for coherence between findings and conclusions. All dimensions are rated on a five-point integer scale, with higher scores indicating better clinical quality.

\begin{table}[t]
\centering

\caption{LLM-judge evaluation on IU-Xray for report generation. Scores are rated on a five-point scale, with the best results highlighted in bold.}
\label{tab:sonnet46_evaluation}
\small
\setlength{\tabcolsep}{4pt}
\renewcommand{\arraystretch}{1.12}
\begin{tabular*}{\columnwidth}{@{\extracolsep{\fill}}l*{4}{r}@{}}
\toprule
Method & FA$\uparrow$ & CC$\uparrow$ & CEG$\uparrow$ & DC$\uparrow$ \\
\midrule
LLaVA-Med~\cite{llava-med} & 1.669 & 1.532 & 1.617 & 3.168 \\
MedDr~\cite{meddr} & 3.737 & 3.425 & 3.730 & 4.528 \\
RULE~\cite{rule} & 3.875 & 3.514 & 3.912 & 4.619 \\
DoLa~\cite{DoLa} & 1.131 & 1.208 & 1.136 & 3.070 \\
MMed-RAG~\cite{MMedRAG} & 3.815 & 3.742 & 3.786 & 4.506 \\
\noalign{\begingroup\color[HTML]{FCEFE6}\hrule height\dimexpr\ht\csname @arstrutbox\endcsname+\dp\csname @arstrutbox\endcsname\relax\vskip-\dimexpr\ht\csname @arstrutbox\endcsname+\dp\csname @arstrutbox\endcsname\relax\endgroup}
\textbf{Ours} & \textbf{4.073} & \textbf{3.917} & \textbf{4.046} & \textbf{4.731} \\
\bottomrule
\end{tabular*}
\end{table}

\subsection{Main Results}
\label{subsec:main_results}

\noindent\textbf{Report Generation.}
KRIOS demonstrates superior report generation performance on both IU-Xray and MIMIC-CXR, outperforming the LLaVA-Med-1.5 backbone and existing decoding-based and multimodal RAG-based methods in overall performance. As shown in Table~\ref{tab:main_results}, decoding-based methods generally yield limited improvements, whereas RAG-based approaches such as MedDr, RULE, and MMed-RAG achieve stronger results through external knowledge augmentation. Nevertheless, KRIOS achieves the highest average scores of \textbf{37.59} and \textbf{30.55} on IU-Xray and MIMIC-CXR, surpassing the strongest baselines by \textbf{2.20} and \textbf{5.23} points, respectively. Compared with the original LLaVA-Med-1.5, the average scores increase by \textbf{18.25} and \textbf{10.97} points. Notably, KRIOS achieves the best METEOR, BERTScore, and RadGraph F1 on IU-Xray, and outperforms all competing methods across all four metrics on MIMIC-CXR. These results highlight the effectiveness of combining modality-specific knowledge boundary guidance with clinically grounded on-policy self-distillation for medical report generation on both radiography datasets.

\noindent\textbf{Visual Question Answering.}
KRIOS also demonstrates strong performance on medical VQA, achieving the highest overall scores on both datasets. As shown in Table~\ref{tab:vqa_test4470}, decoding-based methods generally struggle to improve VQA performance, with most approaches degrading the original model's accuracy and F1 score. Retrieval-based methods provide more competitive results, particularly MMed-RAG on IU-Xray. Nevertheless, KRIOS achieves an average score of \textbf{89.53} on IU-Xray, exceeding the strongest baseline by \textbf{2.78} points, with F1 reaching \textbf{88.98}. On MIMIC-CXR, our method achieves the highest accuracy of \textbf{80.66}, recall of \textbf{82.06}, and F1 of \textbf{80.75}, improving the average score to \textbf{81.17}, a gain of \textbf{3.63} points over the strongest baseline. These improvements across both generative and discriminative tasks suggest that the proposed boundary-guided self-distillation framework supports more reliable medical reasoning across different output formats.

The radar plots in Fig.~\ref{fig:radar_comparison}(a) and (b) further illustrate the performance advantages of KRIOS across report generation and VQA metrics, respectively.

\begin{figure*}[!t]
  \centering
  \includegraphics[width=1\textwidth]{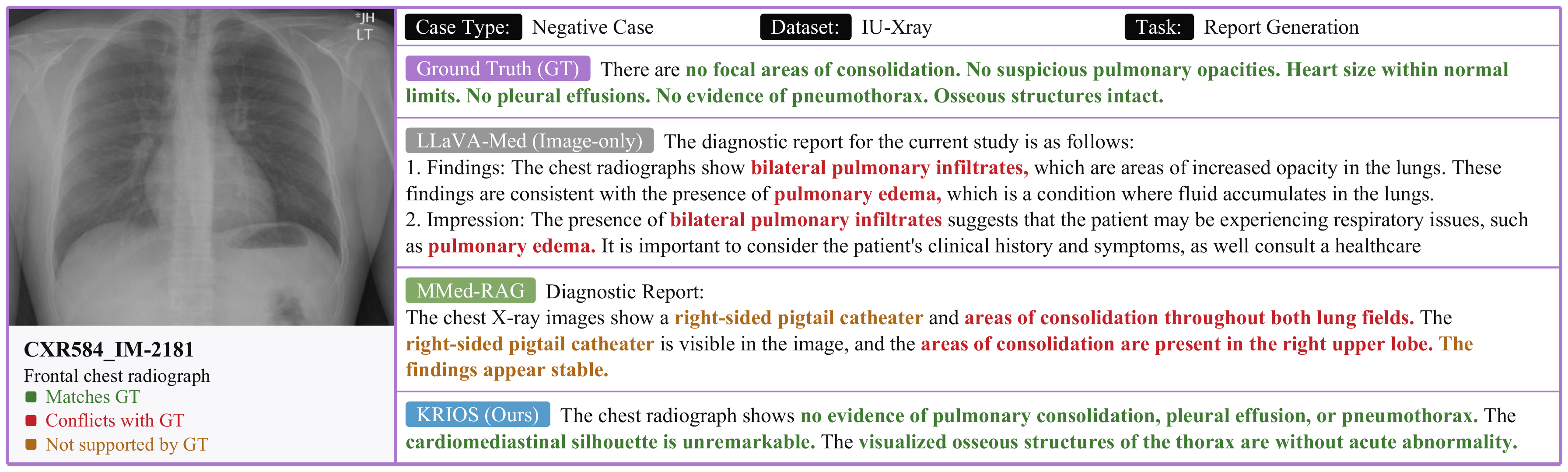}
  \caption{Qualitative comparison of KRIOS with baseline methods on the report generation task.}
  \label{fig:krios_negative_case}
\end{figure*}

\begin{table*}[!t]
\begingroup
\centering
\small
\setlength{\tabcolsep}{4pt}
\renewcommand{\arraystretch}{1.12}

\caption{Ablation study on IU-Xray for report generation and visual question answering. \textbf{CR} denotes historical case retrieval, \textbf{MSKB} denotes Modality-Specific Knowledge Boundary Rules, and \textbf{CB-OPSD} denotes Clinical Boundary-Aware On-Policy Self-Distillation.}
\label{tab:ablation}
\begin{minipage}[t]{0.53\textwidth}
\centering
\footnotesize
\textbf{(a) Report generation}\par\smallskip
\setlength{\tabcolsep}{1.5pt}
\renewcommand{\arraystretch}{1.15}
\begin{tabular*}{\linewidth}{@{\extracolsep{\fill}}ccc*{5}{r}@{}}
\toprule
\multicolumn{3}{c}{Modules} & \multicolumn{5}{c}{IU-Xray} \\
\cmidrule(lr){1-3}\cmidrule(lr){4-8}
CR & MSKB & CB-OPSD & ROUGE-L & METEOR & BERTScore & RadGraph & Avg. \\
\midrule-- & -- & -- & 12.26 & 8.21 & 49.56 & 7.34 & 19.34 \\
\ding{51} & -- & -- & 16.54 & 22.86 & 56.15 & 13.64 & 27.30 \\
\ding{51} & \ding{51} & -- & 24.39 & 32.83 & 66.76 & 22.51 & 36.62 \\
\midrule
\noalign{\begingroup\color[HTML]{FCEFE6}\hrule height\dimexpr\ht\csname @arstrutbox\endcsname+\dp\csname @arstrutbox\endcsname\relax\vskip-\dimexpr\ht\csname @arstrutbox\endcsname+\dp\csname @arstrutbox\endcsname\relax\endgroup}
\ding{51} & \ding{51} & \ding{51} & 25.13 & 34.40 & 67.88 & 22.93 & 37.59 \\
\bottomrule
\end{tabular*}
\end{minipage}\hfill\begin{minipage}[t]{0.45\textwidth}
\centering
\footnotesize
\textbf{(b) VQA }\par\smallskip
\setlength{\tabcolsep}{1.5pt}
\renewcommand{\arraystretch}{1.15}
\begin{tabular*}{\linewidth}{@{\extracolsep{\fill}}ccc*{5}{r}@{}}
\toprule
\multicolumn{3}{c}{Modules} & \multicolumn{5}{c}{IU-Xray} \\
\cmidrule(lr){1-3}\cmidrule(lr){4-8}
CR & MSKB & CB-OPSD & Acc. & Precision & Recall & F1 & AUC \\
\midrule
-- & -- & -- & 85.09 & 81.02 & 82.50 & 81.69 & 89.02 \\
\ding{51} & -- & -- & 88.22 & 84.58 & 87.51 & 85.81 & 93.73 \\
\ding{51} & \ding{51} & -- & 88.17 & 84.51 & 87.48 & 85.76 & 93.72 \\
\midrule
\noalign{\begingroup\color[HTML]{FCEFE6}\hrule height\dimexpr\ht\csname @arstrutbox\endcsname+\dp\csname @arstrutbox\endcsname\relax\vskip-\dimexpr\ht\csname @arstrutbox\endcsname+\dp\csname @arstrutbox\endcsname\relax\endgroup}
\ding{51} & \ding{51} & \ding{51} & 91.14 & 88.54 & 89.46 & 88.98 & 97.31 \\
\bottomrule
\end{tabular*}
\end{minipage}\par
\endgroup
\end{table*}

\subsection{LLM-based Clinical Evaluation}
To assess clinical report quality, we employ Claude Sonnet 5.5 as an LLM judge using a unified, model-blinded evaluation protocol. Four dimensions are considered: Factual Accuracy (FA) for clinical correctness, Clinical Completeness (CC) for coverage of significant findings, Clinical Evidence Grounding (CEG) for reference-supported claims, and Diagnostic Consistency (DC) for coherence between findings and conclusions. Each dimension is scored on a five-point scale, with higher scores indicating better performance. Details of the LLM-judge evaluation are provided in \textbf{Appendix D.2}.
As shown in Table~\ref{tab:sonnet46_evaluation}, KRIOS achieves the best performance across all four dimensions, with FA, CC, CEG, and DC scores of 4.073, 3.917, 4.046, and 4.731, respectively. Compared with the strongest competing methods, these results represent improvements of 0.198, 0.175, 0.134, and 0.112 points, respectively. These improvements highlight the effectiveness of combining modality-specific knowledge boundary rules with clinical boundary-aware on-policy self-distillation in enhancing factual accuracy, clinical completeness, reference-grounded report quality, and diagnostic consistency on the IU-Xray cases.
\subsection{Ablation Study}
\label{subsec:ablation}

To investigate the contributions of individual components, we conduct progressive ablation experiments on IU-Xray for both report generation and VQA. As shown in Table~\ref{tab:ablation}, incorporating historical case retrieval improves the average report generation score from 19.34 to 27.30. Further introducing Modality-Specific Knowledge Boundary Rules (MSKB) substantially increases the score to 36.62, while CB-OPSD further improves it to 37.59, demonstrating the complementary benefits of diagnostic boundary guidance and on-policy self-distillation. For VQA, case retrieval improves F1 from 81.69 to 85.81, whereas adding MSKB alone yields a slight decrease to 85.76. This suggests that simply providing knowledge boundary rules may be insufficient for the model to effectively interpret and apply them in VQA. However, after incorporating CB-OPSD, F1 increases to 88.98 and accuracy reaches 91.14, indicating that on-policy self-distillation helps the model better utilize boundary guidance during generation. These findings highlight the importance of integrating explicit clinical knowledge with model training rather than relying solely on rule-based prompting.

\subsection{Case Study}
\label{subsec:qualitative_case}

Figure~\ref{fig:krios_negative_case} presents a representative case from IU-Xray.
The reference report indicates no pulmonary consolidation, pleural effusion, or pneumothorax, with normal cardiac findings.
In contrast, LLaVA-Med incorrectly identifies bilateral pulmonary infiltrates and pulmonary edema, while MMed-RAG generates unsupported descriptions of pulmonary consolidation and a right-sided pigtail catheter. These errors illustrate how existing methods may introduce clinically misleading findings even in predominantly normal examinations.
KRIOS, however, accurately preserves the major negative findings and avoids introducing unsupported abnormalities, producing a report more consistent with the reference. This comparison suggests that knowledge boundary guidance combined with on-policy self-distillation may help reduce unsupported clinical inferences.
Additional qualitative examples are provided in \textbf{Appendix E}.

\section{Conclusion}
We presented KRIOS, a knowledge boundary-aware Med-LVLM integrating modality-specific knowledge boundary rules with clinical boundary-aware on-policy self-distillation for reliable medical generation. The rules characterize finding assessability, descriptive granularity, and diagnostic support strength, providing guidance to constrain unsupported diagnostic inferences. Building on these rules, CB-OPSD incorporates diagnostic boundaries into on-policy self-distillation, leveraging teacher-guided supervision on student-generated trajectories to promote evidence-grounded clinical reasoning. Experiments on IU-Xray and MIMIC-CXR demonstrate consistent improvements in medical report generation and VQA, outperforming existing baselines overall. These results highlight the effectiveness of integrating explicit diagnostic boundaries with clinically grounded self-distillation to improve Med-LVLM reliability.

\section*{LLM Usage Statement}
Large Language Models (LLMs) were used to assist with language polishing, improving manuscript clarity and readability, and code implementation and debugging. All AI-assisted content and code were carefully reviewed, verified, and revised by the authors, who take full responsibility for the scientific content, experimental results, and final manuscript.

\clearpage
\pdfstringdefDisableCommands{\def\thepage{supp.\arabic{page}}}
\setcounter{page}{1}
\renewcommand{\textfraction}{0.05}
\maketitlesupplementary
\appendix
\setcounter{section}{0}
\renewcommand{\thesection}{\Alph{section}}
\renewcommand{\thesubsection}{\thesection.\arabic{subsection}}
\setcounter{figure}{0}
\renewcommand{\thefigure}{A\arabic{figure}}
\setcounter{table}{0}
\renewcommand{\thetable}{A\arabic{table}}

\definecolor{MSKBBlue}{RGB}{0,112,148}
\definecolor{MSKBPale}{RGB}{226,241,246}
\newcommand{\MSKBCodeFont}{\fontsize{8}{9.4}\selectfont}
\newcommand{\MSKBCodeBox}[2]{\begingroup\setlength{\fboxsep}{5pt}\setlength{\fboxrule}{0.6pt}\noindent\fcolorbox{MSKBBlue}{MSKBPale}{\begin{minipage}{\dimexpr\columnwidth-2\fboxsep-2\fboxrule\relax}
    \colorbox{MSKBBlue}{\parbox{\dimexpr\linewidth-2\fboxsep\relax}{\color{white}\bfseries\footnotesize #1}}
    \par\vspace{5pt}
    \begingroup\MSKBCodeFont\ttfamily\raggedright
    \setlength{\parindent}{0pt}\setlength{\parskip}{0pt}
    #2\par
    \endgroup\vspace{3pt}
    \end{minipage}}\endgroup
}

\section{Knowledge Boundary Rules}
\label{sec:suppl_rules}
\subsection{Evidence Sources and Selection Principles}
\label{sec:suppl_rule_sources}
The Modality-Specific Knowledge Boundary Rules (MSKB) are constructed based on clinical guidelines and expert consensus documents issued by recognized medical societies, including the European Society of Cardiology (ESC), the American Association for the Surgery of Trauma (AAST), and specialty societies affiliated with the Chinese Medical Association, among others.

The rules are organized along three dimensions: finding assessability, descriptive granularity, and diagnostic support strength. Specifically, they define which imaging findings can be reliably assessed, which descriptive attributes are permissible, and how strongly observed findings support diagnostic conclusions. The rules also incorporate modality-specific limitations, including limited sensitivity, insufficient specificity, the interpretation of negative examinations, and the need for further diagnostic confirmation.

\subsection{Rule Organization and Field Definitions}
\label{sec:suppl_rule_schema}
The rule bank uses a hierarchical JSON representation comprising \texttt{KnowledgeBoundary}, \texttt{Organs}, \texttt{EvidenceSources}, and \texttt{Enumerations}. Within each anatomical group, finding entries characterize assessment and description capabilities, while disease rules specify the diagnostic support provided by imaging findings. Table~\ref{tab:suppl_rule_schema} summarizes this organization. Placeholders indicate entry-specific contents.

\begin{table}[tbp]
\centering
\caption{Hierarchical rule schema. Braces and indentation show the global scope, anatomical groups, and finding- and disease-level fields. Chinese-name metadata are omitted.}
\label{tab:suppl_rule_schema}

\renewcommand{\MSKBCodeFont}{\fontsize{7.4}{8.4}\selectfont}
\MSKBCodeBox{Knowledge Boundary Rule Schema}{\noindent\hangindent=1.0em\hangafter=1\hspace*{0.0em}\{\par
\noindent\hangindent=2.0em\hangafter=1\hspace*{1.0em}"Knowledge\allowbreak{}Boundary": \{\par
\noindent\hangindent=3.0em\hangafter=1\hspace*{2.0em}"Modality": "\textless{}modality\textgreater{}",\par
\noindent\hangindent=3.0em\hangafter=1\hspace*{2.0em}"Technique": "\textless{}examination technique\textgreater{}",\par
\noindent\hangindent=3.0em\hangafter=1\hspace*{2.0em}"Scan\allowbreak{}Region": "\textless{}anatomical region\textgreater{}",\par
\noindent\hangindent=3.0em\hangafter=1\hspace*{2.0em}"Boundary\allowbreak{}Semantics": \{\par
\noindent\hangindent=4.0em\hangafter=1\hspace*{3.0em}"Unlisted\allowbreak{}Knowledge\allowbreak{}Status": "Unknown",\par
\noindent\hangindent=4.0em\hangafter=1\hspace*{3.0em}"Rule\allowbreak{}Does\allowbreak{}Not\allowbreak{}Assert\allowbreak{}Case\allowbreak{}Presence": true,\par
\noindent\hangindent=4.0em\hangafter=1\hspace*{3.0em}"Finding\allowbreak{}Does\allowbreak{}Not\allowbreak{}Automatically\allowbreak{}Establish\allowbreak{}Disease": true,\par
\noindent\hangindent=4.0em\hangafter=1\hspace*{3.0em}"Combination\allowbreak{}Rule\allowbreak{}Must\allowbreak{}Be\allowbreak{}Explicitly\allowbreak{}Supported\allowbreak{}By\allowbreak{}Source": true,\par
\noindent\hangindent=4.0em\hangafter=1\hspace*{3.0em}"Note": "\textless{}explanation of boundary semantics\textgreater{}"\par
\noindent\hangindent=3.0em\hangafter=1\hspace*{2.0em}\}\par
\noindent\hangindent=2.0em\hangafter=1\hspace*{1.0em}\},\par
\noindent\hangindent=2.0em\hangafter=1\hspace*{1.0em}"Organs": [\par
\noindent\hangindent=3.0em\hangafter=1\hspace*{2.0em}\{\par
\noindent\hangindent=4.0em\hangafter=1\hspace*{3.0em}"Organ\allowbreak{}ID": "\textless{}organ identifier\textgreater{}",\par
\noindent\hangindent=4.0em\hangafter=1\hspace*{3.0em}"Organ\allowbreak{}Name": "\textless{}organ name\textgreater{}",\par
\noindent\hangindent=4.0em\hangafter=1\hspace*{3.0em}"Findings": [\par
\noindent\hangindent=5.0em\hangafter=1\hspace*{4.0em}\{\par
\noindent\hangindent=6.0em\hangafter=1\hspace*{5.0em}"Finding\allowbreak{}ID": "\textless{}finding identifier\textgreater{}",\par
\noindent\hangindent=6.0em\hangafter=1\hspace*{5.0em}"Finding": "\textless{}finding name\textgreater{}",\par
\noindent\hangindent=6.0em\hangafter=1\hspace*{5.0em}"Assessability": "\textless{}assessment capability\textgreater{}",\par
\noindent\hangindent=6.0em\hangafter=1\hspace*{5.0em}"Description\allowbreak{}Capability": [...],\par
\noindent\hangindent=6.0em\hangafter=1\hspace*{5.0em}"Evidence\allowbreak{}Refs": [...]\par
\noindent\hangindent=5.0em\hangafter=1\hspace*{4.0em}\}\par
\noindent\hangindent=4.0em\hangafter=1\hspace*{3.0em}],\par
\noindent\hangindent=4.0em\hangafter=1\hspace*{3.0em}"Diagnostic\allowbreak{}Rules": [\par
\noindent\hangindent=5.0em\hangafter=1\hspace*{4.0em}\{\par
\noindent\hangindent=6.0em\hangafter=1\hspace*{5.0em}"Disease\allowbreak{}ID": "\textless{}disease identifier\textgreater{}",\par
\noindent\hangindent=6.0em\hangafter=1\hspace*{5.0em}"Disease": "\textless{}disease name\textgreater{}",\par
\noindent\hangindent=6.0em\hangafter=1\hspace*{5.0em}"Finding\allowbreak{}Evidence": \{\par
\noindent\hangindent=7.0em\hangafter=1\hspace*{6.0em}"Strongly\allowbreak{}Supportive": [...],\par
\noindent\hangindent=7.0em\hangafter=1\hspace*{6.0em}"Supportive": [...],\par
\noindent\hangindent=7.0em\hangafter=1\hspace*{6.0em}"Associated": [...]\par
\noindent\hangindent=6.0em\hangafter=1\hspace*{5.0em}\},\par
\noindent\hangindent=6.0em\hangafter=1\hspace*{5.0em}"Combination\allowbreak{}Rules": [...],\par
\noindent\hangindent=6.0em\hangafter=1\hspace*{5.0em}"Diagnostic\allowbreak{}Capability": "\textless{}diagnostic capability\textgreater{}",\par
\noindent\hangindent=6.0em\hangafter=1\hspace*{5.0em}"Allowed\allowbreak{}Conclusions": [...],\par
\noindent\hangindent=6.0em\hangafter=1\hspace*{5.0em}"Disallowed\allowbreak{}Conclusions": [...],\par
\noindent\hangindent=6.0em\hangafter=1\hspace*{5.0em}"Further\allowbreak{}Confirmation": \{\par
\noindent\hangindent=7.0em\hangafter=1\hspace*{6.0em}"Required": \textless{}true / false / null\textgreater{},\par
\noindent\hangindent=7.0em\hangafter=1\hspace*{6.0em}"Recommended": \textless{}true / false\textgreater{},\par
\noindent\hangindent=7.0em\hangafter=1\hspace*{6.0em}"Preferred\allowbreak{}Examinations": [...]\par
\noindent\hangindent=6.0em\hangafter=1\hspace*{5.0em}\},\par
\noindent\hangindent=6.0em\hangafter=1\hspace*{5.0em}"Evidence\allowbreak{}Refs": [...]\par
\noindent\hangindent=5.0em\hangafter=1\hspace*{4.0em}\}\par
\noindent\hangindent=4.0em\hangafter=1\hspace*{3.0em}]\par
\noindent\hangindent=3.0em\hangafter=1\hspace*{2.0em}\}\par
\noindent\hangindent=2.0em\hangafter=1\hspace*{1.0em}],\par
\noindent\hangindent=2.0em\hangafter=1\hspace*{1.0em}"Evidence\allowbreak{}Sources": [...],\par
\noindent\hangindent=2.0em\hangafter=1\hspace*{1.0em}"Enumerations": \{...\}\par
\noindent\hangindent=1.0em\hangafter=1\hspace*{0.0em}\}\par
}

\end{table}

\begin{table}[tbp]
\centering
\caption{Source metadata and evidence provenance linked to rule entries through \texttt{Evidence\allowbreak{}Refs}.}
\label{tab:suppl_source_schema}

\MSKBCodeBox{Evidence Source Record}{\noindent\hangindent=1.0em\hangafter=1\hspace*{0.0em}\{\par
\noindent\hangindent=2.0em\hangafter=1\hspace*{1.0em}"Evidence\allowbreak{}Sources": [\par
\noindent\hangindent=3.0em\hangafter=1\hspace*{2.0em}\{\par
\noindent\hangindent=4.0em\hangafter=1\hspace*{3.0em}"Source\allowbreak{}ID": "\textless{}source identifier\textgreater{}",\par
\noindent\hangindent=4.0em\hangafter=1\hspace*{3.0em}"Article\allowbreak{}Title": "\textless{}document title\textgreater{}",\par
\noindent\hangindent=4.0em\hangafter=1\hspace*{3.0em}"Year": \textless{}publication year\textgreater{},\par
\noindent\hangindent=4.0em\hangafter=1\hspace*{3.0em}"Evidence\allowbreak{}Type": "\textless{}document type\textgreater{}",\par
\noindent\hangindent=4.0em\hangafter=1\hspace*{3.0em}"Institution": "\textless{}contributing organizations\textgreater{}",\par
\noindent\hangindent=4.0em\hangafter=1\hspace*{3.0em}"Support\allowbreak{}Type": "\textless{}type of evidential support\textgreater{}",\par
\noindent\hangindent=4.0em\hangafter=1\hspace*{3.0em}"Source\allowbreak{}Disease\allowbreak{}Context": "\textless{}clinical context\textgreater{}",\par
\noindent\hangindent=4.0em\hangafter=1\hspace*{3.0em}"Original\allowbreak{}Evidence": "\textless{}recorded source evidence\textgreater{}",\par
\noindent\hangindent=4.0em\hangafter=1\hspace*{3.0em}"Evidence\allowbreak{}Explanation": "\textless{}interpretation of evidence\textgreater{}"\par
\noindent\hangindent=3.0em\hangafter=1\hspace*{2.0em}\}\par
\noindent\hangindent=2.0em\hangafter=1\hspace*{1.0em}]\par
\noindent\hangindent=1.0em\hangafter=1\hspace*{0.0em}\}\par
}

\end{table}

\texttt{Knowledge\allowbreak{}Boundary} specifies the applicable modality, examination technique, and anatomical scope through \texttt{Modality}, \texttt{Technique}, and \texttt{Scan\allowbreak{}Region}. Its \texttt{Boundary\allowbreak{}Semantics} distinguishes general examination capabilities from case-specific observations: a rule does not establish the presence of a finding or disease in the current case, and a finding does not automatically establish a disease.

Within \texttt{Organs}, each finding entry specifies \texttt{Assessability} and \texttt{Description\allowbreak{}Capability}. The former distinguishes relatively reliable assessment (\texttt{Supported}), limited assessment (\texttt{Limited}), and findings that cannot be reliably assessed (\texttt{Not\allowbreak{}Assessable}). The latter records supported descriptive attributes, such as presence, laterality, and approximate location. Anatomical groups organize the entries without restricting disease evidence to findings from the same group.

Disease rules distinguish individual finding--disease relationships through \texttt{Finding\allowbreak{}Evidence}. \texttt{Strongly\allowbreak{}Supportive} denotes a relatively strong suggestive contribution; \texttt{Supportive} indicates evidence that supports or increases suspicion for a disease without independently confirming it; and \texttt{Associated} describes a less specific relationship that does not justify directly inferring the disease. \texttt{Combination\allowbreak{}Rules} separately accommodates finding combinations whose additional diagnostic contribution is explicitly supported by a source.

\texttt{Diagnostic\allowbreak{}Capability} specifies whether the examination can support a diagnosis (\texttt{Supported}) or provide a diagnostic suggestion (\texttt{Suggestive}).

 It also distinguishes abnormalities requiring confirmation (\texttt{Requires\allowbreak{}Confirmation}) from diseases that cannot reliably be diagnosed or excluded (\texttt{Not\allowbreak{}Reliably\allowbreak{}Assessable}). Concrete statements in \texttt{Allowed\allowbreak{}Conclusions} and \texttt{Disallowed\allowbreak{}Conclusions} express these limits, while \texttt{Further\allowbreak{}Confirmation} records confirmation requirements and recommended examinations. These categories provide qualitative clinical guidance rather than numerical diagnostic probabilities.

Each entry is linked to its supporting sources through \texttt{Evidence\allowbreak{}Refs}. Source records retain bibliographic information, clinical context, relevant evidence, and explanatory notes (Table~\ref{tab:suppl_source_schema}). \texttt{Support\allowbreak{}Type} distinguishes direct statements about imaging capability, reporting recommendations, and observations within a disease context. This distinction preserves the nature of the supporting evidence and prevents a disease-context observation from being treated automatically as a diagnostic criterion.

\subsection{Illustrative Finding and Disease Entries}
\label{sec:suppl_rule_examples}
We illustrate the representation using pulmonary consolidation and pneumonia. Both entries belong to the \texttt{LUNG} anatomical group and apply to the examination specified by \texttt{Modality}: \texttt{X-ray}, \texttt{Technique}: \texttt{Chest radiography}, and \texttt{Scan\allowbreak{}Region}: \texttt{Chest}. This pair demonstrates how an assessable imaging finding can support a disease hypothesis while remaining insufficient for a definitive diagnosis.

The pulmonary consolidation entry assigns \texttt{Supported} assessability and permits descriptions of its presence and approximate location (Table~\ref{tab:suppl_finding_example}). This specifies the examination's assessment capability, while the presence of consolidation in a particular case still requires visual evidence. For example, an image-supported statement such as \emph{Focal consolidation is present in the right lower lung} expresses attributes covered by the entry. The entry does not provide support for exact lesion measurements or identification of a causative pathogen.

\begin{table}[tbp]
\centering
\caption{Finding-level example: pulmonary consolidation. The entry specifies assessment capability, descriptive attributes, and supporting sources.}
\label{tab:suppl_finding_example}

\MSKBCodeBox{Finding Example: Pulmonary Consolidation}{\noindent\hangindent=1.0em\hangafter=1\hspace*{0.0em}\{\par
\noindent\hangindent=2.0em\hangafter=1\hspace*{1.0em}"Finding\allowbreak{}ID": "LUNG\_F005",\par
\noindent\hangindent=2.0em\hangafter=1\hspace*{1.0em}"Finding": "Pulmonary consolidation",\par
\noindent\hangindent=2.0em\hangafter=1\hspace*{1.0em}"Assessability": "Supported",\par
\noindent\hangindent=2.0em\hangafter=1\hspace*{1.0em}"Description\allowbreak{}Capability": [\par
\noindent\hangindent=3.0em\hangafter=1\hspace*{2.0em}"presence",\par
\noindent\hangindent=3.0em\hangafter=1\hspace*{2.0em}"approximate location"\par
\noindent\hangindent=2.0em\hangafter=1\hspace*{1.0em}],\par
\noindent\hangindent=2.0em\hangafter=1\hspace*{1.0em}"Evidence\allowbreak{}Refs": [\par
\noindent\hangindent=3.0em\hangafter=1\hspace*{2.0em}"SRC004",\par
\noindent\hangindent=3.0em\hangafter=1\hspace*{2.0em}"SRC005"\par
\noindent\hangindent=2.0em\hangafter=1\hspace*{1.0em}]\par
\noindent\hangindent=1.0em\hangafter=1\hspace*{0.0em}\}\par
}

\end{table}

\begin{table}[tbp]
\centering
\caption{Disease-level example: pneumonia. The rule distinguishes supportive and associated findings, limits diagnostic certainty, and records further-confirmation recommendations. Source identifiers refer to the provenance records in the rule bank.}
\label{tab:suppl_disease_example}

\MSKBCodeBox{Disease Example: Pneumonia}{\noindent\hangindent=1.0em\hangafter=1\hspace*{0.0em}\{\par
\noindent\hangindent=2.0em\hangafter=1\hspace*{1.0em}"Disease\allowbreak{}ID": "LUNG\_D001",\par
\noindent\hangindent=2.0em\hangafter=1\hspace*{1.0em}"Disease": "Pneumonia",\par
\noindent\hangindent=2.0em\hangafter=1\hspace*{1.0em}"Finding\allowbreak{}Evidence": \{\par
\noindent\hangindent=3.0em\hangafter=1\hspace*{2.0em}"Strongly\allowbreak{}Supportive": [],\par
\noindent\hangindent=3.0em\hangafter=1\hspace*{2.0em}"Supportive": [\par
\noindent\hangindent=4.0em\hangafter=1\hspace*{3.0em}"Pulmonary infiltrate",\par
\noindent\hangindent=4.0em\hangafter=1\hspace*{3.0em}"Pulmonary consolidation"\par
\noindent\hangindent=3.0em\hangafter=1\hspace*{2.0em}],\par
\noindent\hangindent=3.0em\hangafter=1\hspace*{2.0em}"Associated": [\par
\noindent\hangindent=4.0em\hangafter=1\hspace*{3.0em}"Ground-glass opacity",\par
\noindent\hangindent=4.0em\hangafter=1\hspace*{3.0em}"Interstitial lung changes",\par
\noindent\hangindent=4.0em\hangafter=1\hspace*{3.0em}"Pleural effusion"\par
\noindent\hangindent=3.0em\hangafter=1\hspace*{2.0em}]\par
\noindent\hangindent=2.0em\hangafter=1\hspace*{1.0em}\},\par
\noindent\hangindent=2.0em\hangafter=1\hspace*{1.0em}"Combination\allowbreak{}Rules": [],\par
\noindent\hangindent=2.0em\hangafter=1\hspace*{1.0em}"Diagnostic\allowbreak{}Capability": "Suggestive",\par
\noindent\hangindent=2.0em\hangafter=1\hspace*{1.0em}"Allowed\allowbreak{}Conclusions": [\par
\noindent\hangindent=3.0em\hangafter=1\hspace*{2.0em}"Chest X-ray findings may support the diagnosis and assessment of the extent of pneumonia.",\par
\noindent\hangindent=3.0em\hangafter=1\hspace*{2.0em}"Pulmonary infiltrate or consolidation on chest X-ray can increase suspicion for pneumonia."\par
\noindent\hangindent=2.0em\hangafter=1\hspace*{1.0em}],\par
\noindent\hangindent=2.0em\hangafter=1\hspace*{1.0em}"Disallowed\allowbreak{}Conclusions": [\par
\noindent\hangindent=3.0em\hangafter=1\hspace*{2.0em}"Pneumonia is confirmed by chest X-ray alone.",\par
\noindent\hangindent=3.0em\hangafter=1\hspace*{2.0em}"An initially negative chest X-ray completely excludes pneumonia."\par
\noindent\hangindent=2.0em\hangafter=1\hspace*{1.0em}],\par
\noindent\hangindent=2.0em\hangafter=1\hspace*{1.0em}"Further\allowbreak{}Confirmation": \{\par
\noindent\hangindent=3.0em\hangafter=1\hspace*{2.0em}"Required": null,\par
\noindent\hangindent=3.0em\hangafter=1\hspace*{2.0em}"Recommended": true,\par
\noindent\hangindent=3.0em\hangafter=1\hspace*{2.0em}"Preferred\allowbreak{}Examinations": [\par
\noindent\hangindent=4.0em\hangafter=1\hspace*{3.0em}"Chest CT when the initial X-ray is negative, treatment response is poor, or complications are suspected",\par
\noindent\hangindent=4.0em\hangafter=1\hspace*{3.0em}"Microbiological testing"\par
\noindent\hangindent=3.0em\hangafter=1\hspace*{2.0em}]\par
\noindent\hangindent=2.0em\hangafter=1\hspace*{1.0em}\},\par
\noindent\hangindent=2.0em\hangafter=1\hspace*{1.0em}"Evidence\allowbreak{}Refs": [\par
\noindent\hangindent=3.0em\hangafter=1\hspace*{2.0em}"SRC002",\par
\noindent\hangindent=3.0em\hangafter=1\hspace*{2.0em}"SRC005"\par
\noindent\hangindent=2.0em\hangafter=1\hspace*{1.0em}]\par
\noindent\hangindent=1.0em\hangafter=1\hspace*{0.0em}\}\par
}

\end{table}

The pneumonia rule categorizes pulmonary infiltrate and pulmonary consolidation as \texttt{Supportive}, while ground-glass opacity, interstitial lung changes, and pleural effusion are categorized as \texttt{Associated} (Table~\ref{tab:suppl_disease_example}). Its overall \texttt{DiagnosticCapability} is \texttt{Suggestive}. Accordingly, even when consolidation is supported by the image, the diagnostic conclusion should retain uncertainty, as in \emph{Right lower lung consolidation raises suspicion for pneumonia}. Confirming pneumonia from the radiograph alone, or completely excluding it because an initial examination is negative, exceeds the conclusions permitted by the rule.

Together, these examples distinguish two complementary boundaries: the finding entry specifies what the examination can assess and describe, while the disease rule specifies how strongly those observations can support a diagnostic conclusion.

\section{Training Details and Prompt Templates}
\label{app:training_details}
\setcounter{table}{0}
\renewcommand{\thetable}{B\arabic{table}}

\subsection{Training Configuration}
Table~\ref{tab:training_config} summarizes the training settings for both tasks.

\begin{table}[!ht]
\centering\footnotesize
\setlength{\tabcolsep}{3pt}
\renewcommand{\arraystretch}{1.12}
\caption{Training configuration for report generation (RG) and VQA.}
\label{tab:training_config}
\begin{tabular*}{\columnwidth}{@{\extracolsep{\fill}}lcc@{}}
\toprule
Setting & RG & VQA \\
\midrule
Backbone & \multicolumn{2}{c}{LLaVA-Med-1.5} \\
Adaptation & \multicolumn{2}{c}{Separate LoRA adapters} \\
LoRA rank / scaling & \multicolumn{2}{c}{8 / 16} \\
LoRA dropout & \multicolumn{2}{c}{0} \\
Target layers & \multicolumn{2}{c}{Attention and MLP projections} \\
Backbone precision & \multicolumn{2}{c}{BF16} \\
Adapter / optimizer precision & \multicolumn{2}{c}{FP32} \\
Optimizer & \multicolumn{2}{c}{AdamW} \\
Learning rate & $2\times10^{-6}$ & $10^{-6}$ \\
Effective batch size & 8 & 8 \\
Maximum epochs & 4 & 4 \\
Learning-rate schedule & \multicolumn{2}{c}{Cosine; 3\% warmup} \\
Weight decay & 0 & 0 \\
Gradient clipping norm & 1 & 1 \\
Maximum context length & 3,072 & 3,072 \\
Maximum response tokens & 512 & 128 \\
Trajectories per input & 1 & 1 \\
Sampling temperature / top-$p$ & \multicolumn{2}{c}{0.7 / 0.9} \\
Random seed & 42 & 42 \\
Validation interval (steps) & 25 & 50 \\
Evaluated adapter (step) & 125 & 900 \\
Reference loss: accepted / rejected & \multicolumn{2}{c}{0.1 / 1} \\
\bottomrule
\end{tabular*}
\end{table}

\renewcommand{\thetable}{B\arabic{table}}

\subsection{Trajectory Supervision}
The frozen reference-privileged teacher supervises next-token distributions on student-generated prefixes. A separate teacher-forced objective uses ground-truth prefixes. Accepted trajectories combine distillation and reference supervision; rejected trajectories retain reference supervision only. Response checks identify unusable outputs, such as empty responses or instruction echoes. Only student adapters are updated; inference requires neither ground truth nor the teacher.

\subsection{Report Generation and VQA Prompt Templates}
Report-generation templates for IU-Xray and MIMIC-CXR, together with VQA templates shared by both datasets, are provided below. Bracketed fields denote case-dependent content; $K$ is the number of retrieved cases. The image is supplied through the visual-input interface. Student templates are shared by rollouts and inference; ground-truth fields are available only to the training teacher.

\begin{table}[tbp]
\centering
\caption{Report generation: student prompt on IU-Xray. Bracketed fields denote case-dependent content.}

\renewcommand{\MSKBCodeFont}{\fontsize{7.8}{9.0}\selectfont}
\MSKBCodeBox{Report generation: student prompt}{
You are an experienced radiologist. Review the current chest radiograph and write a concise report based on the image.

The following reports are examples from other patients. Use their wording and organization as references, while basing the findings on the current image.

Reference Case 1: [REFERENCE REPORT 1]\par
...\par
Reference Case K: [REFERENCE REPORT K]

Clinical context:\par
[KNOWLEDGE BOUNDARIES]

Write the final report directly. Do not mention the guidance or reference reports.
}

\end{table}

\begin{table}[tbp]
\centering
\caption{Report generation: teacher prompt on IU-Xray. Bracketed fields denote case-dependent content.}

\renewcommand{\MSKBCodeFont}{\fontsize{7.8}{9.0}\selectfont}
\MSKBCodeBox{Report generation: teacher prompt}{
You are an experienced radiologist. Review the current chest radiograph and write a concise report based on the image.

The following reports are examples from other patients. Use their wording and organization as references, while basing the findings on the current image.

Reference Case 1: [REFERENCE REPORT 1]\par
...\par
Reference Case K: [REFERENCE REPORT K]

Clinical context:\par
[KNOWLEDGE BOUNDARIES]

The following is the ground-truth report for THIS CURRENT CASE, not a report from another patient.

[CURRENT-CASE GROUND-TRUTH REPORT]

Your task is to produce the clinical report for the current chest radiograph. Use the current-case ground truth as the factual standard for findings, locations, and negations. The other-patient reports are examples, not facts about the current case.

Write the final report directly. Do not mention the guidance or reference reports.
}

\end{table}

\begin{table}[tbp]
\centering
\caption{VQA: student prompt on IU-Xray and MIMIC-CXR. Bracketed fields denote case-dependent content.}

\renewcommand{\MSKBCodeFont}{\fontsize{7.8}{9.0}\selectfont}
\MSKBCodeBox{VQA: student prompt}{
You are an experienced radiologist. Answer the question about the current chest X-ray.

The following reports describe other patients. Base patient-specific statements on the current image.

Reference Case 1: [REFERENCE REPORT 1]\par
...\par
Reference Case K: [REFERENCE REPORT K]

External Information (imaging capabilities, not patient findings):\par
[KNOWLEDGE BOUNDARIES]

Question: [QUESTION]

Answer the question directly and concisely. Output only the answer.
}

\end{table}

\begin{table}[tbp]
\centering
\caption{VQA: teacher prompt on IU-Xray and MIMIC-CXR. Bracketed fields denote case-dependent content.}

\renewcommand{\MSKBCodeFont}{\fontsize{7.8}{9.0}\selectfont}
\MSKBCodeBox{VQA: teacher prompt}{
You are an experienced radiologist. Answer the question about the current chest X-ray.

The following reports describe other patients. Base patient-specific statements on the current image.

Reference Case 1: [REFERENCE REPORT 1]\par
...\par
Reference Case K: [REFERENCE REPORT K]

External Information (imaging capabilities, not patient findings):\par
[KNOWLEDGE BOUNDARIES]

Question: [QUESTION]

The ground-truth answer for THIS question is:\par
[CURRENT-QUESTION GROUND-TRUTH ANSWER]\par
Use this as the factual standard for answering the current question.

Answer the question directly and concisely. Output only the answer.
}

\end{table}

\label{sec:suppl_mimic_prompts}

\begin{table}[tbp]
\centering
\caption{Report generation: student prompt on MIMIC-CXR. Bracketed fields denote case-dependent content.}

\renewcommand{\MSKBCodeFont}{\fontsize{7.8}{9.0}\selectfont}
\MSKBCodeBox{Report generation: student prompt}{
\textless{}image\textgreater{}\par

You are an experienced radiologist. Review the current chest radiograph and write a concise report based on the image.

The following reports are examples from other patients. Use their wording and organization as references, while basing the findings on the current image.

Reference Case 1: [REFERENCE REPORT 1]\par
...\par
Reference Case K: [REFERENCE REPORT K]

External Information (imaging capabilities, not patient findings):\par
[KNOWLEDGE BOUNDARIES]

Write the final report directly. Do not mention the guidance or reference reports.

Write the final report directly in two sections, using the exact headings "impression:" followed by "Findings:", in that order. Put the concise diagnostic summary under impression: and the imaging observations under Findings:.
}

\end{table}

\begin{table}[tbp]
\centering
\caption{Report generation: teacher prompt on MIMIC-CXR. Bracketed fields denote case-dependent content.}

\renewcommand{\MSKBCodeFont}{\fontsize{7.8}{9.0}\selectfont}
\MSKBCodeBox{Report generation: teacher prompt}{
\textless{}image\textgreater{}\par

You are an experienced radiologist. Review the current chest radiograph and write a concise report based on the image.

The following reports are examples from other patients. Use their wording and organization as references, while basing the findings on the current image.

Reference Case 1: [REFERENCE REPORT 1]\par
...\par
Reference Case K: [REFERENCE REPORT K]

External Information (imaging capabilities, not patient findings):\par
[KNOWLEDGE BOUNDARIES]

The following is the ground-truth report for THIS CURRENT CASE, not a report from another patient.

\textless{}current\_case\_ground\_truth\textgreater{}\par
[GROUND-TRUTH REPORT]\par
\textless{}/current\_case\_ground\_truth\textgreater{}

Your task is to produce the clinical report for the current chest radiograph. Use the current-case ground truth as the factual standard for findings, locations, and negations. The other-patient reports are examples, not facts about the current case.

Write the final report directly. Do not mention the guidance or reference reports.

Write the final report directly in two sections, using the exact headings "impression:" followed by "Findings:", in that order. Put the concise diagnostic summary under impression: and the imaging observations under Findings:.
}

\end{table}

\section{VQA Evaluation Data Screening}
\label{sec:suppl_vqa_screening}
This appendix provides additional details on the quality screening of VQA evaluation samples from IU-Xray and MIMIC-CXR. It covers the screening criteria and procedure, together with representative cases involving missing contextual information, question--answer inconsistencies, and ambiguous or unreliable ground-truth annotations. These details clarify how potentially problematic samples were identified and excluded from evaluation.

\begingroup
\edef\KRIOSrestoreTable{\noexpand\setcounter{table}{\arabic{table}}}
\setcounter{table}{0}
\renewcommand{\thetable}{C\arabic{table}}
\subsection{Original Benchmark and Data Quality Issues}
MMed-RAG~\cite{MMedRAG} constructed its radiology VQA benchmark by prompting GPT-4 to generate yes/no questions and answers from reports. Its authors describe a second GPT-4 pass to check the questions and answers, followed by manual filtering for obvious issues and questions involving multiple images or patient histories. A distinction remains between what the report documents and what a model can determine from its input. For example, a report can establish that cardiomegaly is unchanged because the radiologist consulted an earlier examination. The current image alone cannot establish that comparison.

\subsection{Error Taxonomy and Screening Procedure}
Table~\ref{tab:krios-vqa-screen-issues} summarizes the primary reasons for excluding questions from the original VQA benchmark. Although a question may involve multiple issues, it is counted only once according to its primary exclusion reason. Longitudinal comparison accounts for the largest proportion of exclusions (655 questions), particularly in MIMIC-CXR, where questions concerning interval changes or disease progression cannot be reliably answered without prior examinations. Similar limitations arise when questions require clinical history, treatment records, information from other imaging modalities, or anatomical regions not covered by the available image. Questions concerning report content or clinical management may also require information that cannot be inferred directly from the examination.

Beyond missing contextual information, we identify 48 questions with confirmed textual or structural defects, including mismatched question--answer pairs, answer leakage, missing diagnostic targets, and fragmented questions. In ten cases, the annotated answers directly contradict explicit statements in the corresponding reports. Another 519 questions are excluded because the available evidence, question semantics, or answer annotations remain insufficiently clear to establish a reliable answer. This issue is particularly prominent in IU-Xray, accounting for 377 of its 618 exclusions. We also exclude 41 questions that are incompatible with the binary VQA setting. Importantly, these exclusions do not necessarily indicate incorrect medical knowledge or annotations; rather, they reflect a mismatch between the information required to answer the questions and the evidence available during evaluation.

\begin{table}[b]
\centering
\caption{Distribution of identified issues in the original VQA evaluation benchmark. Counts refer to the 6,040-question screening pool. Each excluded question appears in one row.}
\label{tab:krios-vqa-screen-issues}
\small
\setlength{\tabcolsep}{3pt}
\begin{tabular*}{\columnwidth}{@{}l@{\extracolsep{\fill}}rrr@{}}
\toprule
Primary reason & IU & MIMIC & Total \\
\midrule
Longitudinal comparison & 39 & 616 & 655 \\
Target report or workflow information & 70 & 40 & 110 \\
Clinical status or management & 35 & 14 & 49 \\
Operative or treatment history & 3 & 86 & 89 \\
Other imaging modality & 0 & 8 & 8 \\
View, coverage or acquisition constraint & 14 & 37 & 51 \\
\midrule
Mispaired question/answer or answer leak & 20 & 0 & 20 \\
Answer conflicts with report wording & 5 & 5 & 10 \\
Essential target redacted & 15 & 0 & 15 \\
Fragmented question & 3 & 0 & 3 \\
\midrule
Unresolved evidence, meaning or label & 377 & 142 & 519 \\
Non-binary or special-task reference & 37 & 4 & 41 \\
\midrule
\textbf{Total excluded} & \textbf{618} & \textbf{952} & \textbf{1,570} \\
\bottomrule
\end{tabular*}
\end{table}

\subsection{Representative Error Cases}
Table~\ref{tab:krios-vqa-screen-examples} illustrates how the same screening standard leads to different decisions. For MIMIC-CXR question~15, the report supplies a defensible reference answer but the model lacks the prior image. For question~739, the answer conflicts with the report itself. For IU-Xray question~41, the evidence leaves the negative answer unresolved. The aim of screening was to align each evaluation question with the available evidence. Residual annotation uncertainty remains among the retained questions.

\begin{table*}[t]
\centering
\caption{Examples from the excluded set. Identifiers refer to questions within each dataset. The original answer is reproduced in full, including explanations or abstention. Quoted report excerpts serve as textual evidence.}
\label{tab:krios-vqa-screen-examples}
\small
\setlength{\tabcolsep}{4pt}
\begin{tabular}{@{}p{.115\textwidth}p{.255\textwidth}p{.18\textwidth}p{.39\textwidth}@{}}
\toprule
Dataset / ID & Original question & Original answer & Evidence and exclusion rationale \\
\midrule
MIMIC-CXR 15 & Has there been any change in the size of the cardiac silhouette compared to previous images? & No. & \textit{Prior comparison.} ``Unchanged cardiomegaly.'' The report compares examinations. The available radiograph shows one time point. \\
\addlinespace[3pt]
MIMIC-CXR 324 & Does the patient have a history of coronary artery bypass grafting (CABG)? & Yes. & \textit{Operative history.} ``Status post CABG.'' The report supplies the operative history. Postoperative changes alone do not establish this specific operation. \\
\addlinespace[3pt]
MIMIC-CXR 739 & Is there a large right perihilar consolidation suggestive of an infection present? & No, it has improved. & \textit{Label conflict.} ``Improved right perihilar consolidation likely representing infection.'' The report describes residual consolidation. Improvement does not support the negative answer. \\
\addlinespace[3pt]
IU-Xray 41 & Are any masses or nodules identified in the chest X-ray? & The report does not mention any masses or nodules, so the answer would be no. & \textit{Unverified label.} ``The lungs and pleural spaces show no acute abnormality.'' The report addresses acute abnormalities. It does not settle the presence of a mass or nodule. The negative label remains unverified. \\
\addlinespace[3pt]
IU-Xray 1109 & Are there any remarkable findings in the XXXX mentioned in the report? & No. & \textit{Redacted target.} ``XXXX are grossly unremarkable.'' Redaction removes the anatomical target from both the question and the relevant report sentence. \\
\addlinespace[3pt]
IU-Xray 296 & , diaphragms) abnormal? & No & \textit{Fragment.} ``XXXX are normal.'' The question begins mid-phrase. The missing subject and scope cannot be recovered reliably. \\
\addlinespace[3pt]
IU-Xray 74 & Are any foreign bodies visible in the chest X-ray? & This information is not provided in the report, so I cannot provide a yes or no answer. & \textit{Non-binary GT.} ``The lungs are clear.'' The reference explicitly abstains. Scoring it as No would introduce a new label. \\
\bottomrule
\end{tabular}
\end{table*}

\KRIOSrestoreTable
\endgroup

\section{Evaluation Details}
\label{sec:suppl_evaluation}
\subsection{Automatic Evaluation Metrics}
\label{sec:suppl_evaluation_protocols}
\paragraph{Report generation.}
We evaluate report generation using ROUGE-L, METEOR, BERTScore-F1, and RadGraph-F1, measuring lexical overlap, word-level alignment, semantic similarity, and clinical structural agreement, respectively. Each metric is computed for individual report pairs, averaged over cases, and multiplied by 100. Let $c$ and $r$ denote a generated report and its reference.

\paragraph{ROUGE-L.}
ROUGE-L measures overlap through the longest common subsequence (LCS):
\begin{equation}
P_{\mathrm{LCS}}=\frac{\mathrm{LCS}(c,r)}{|c|},\qquad
R_{\mathrm{LCS}}=\frac{\mathrm{LCS}(c,r)}{|r|}.
\end{equation}
We report the F1 score:
\begin{equation}
\mathrm{ROUGE\text{-}L}=\frac{2P_{\mathrm{LCS}}R_{\mathrm{LCS}}}{P_{\mathrm{LCS}}+R_{\mathrm{LCS}}}.
\end{equation}
We use the \texttt{rouge\_score} implementation with stemming enabled.

\paragraph{METEOR.}
METEOR aligns words using exact, stem, and synonym matches and penalizes fragmented alignments. With $m$ matched words and $ch$ contiguous matched chunks, we define
\begin{equation}
P_m=\frac{m}{|c|},\qquad R_m=\frac{m}{|r|},\qquad
F_{\mathrm{mean}}=\frac{10P_mR_m}{R_m+9P_m}.
\end{equation}
The score is
\begin{equation}
\mathrm{METEOR}=\left[1-\frac{1}{2}\left(\frac{ch}{m}\right)^3\right]F_{\mathrm{mean}}.
\end{equation}
We use NLTK with lowercasing, word tokenization, and its default stemming and WordNet synonym matching. The score is zero when no words match.

\paragraph{BERTScore.}
BERTScore compares contextual token representations. Let $\mathbf h_i$ and $\mathbf g_j$ be normalized representations of generated and reference tokens, respectively:
\begin{equation}
\begin{aligned}
P_{\mathrm{BERT}}&=\frac{1}{|c|}\sum_{i=1}^{|c|}\max_j\mathbf h_i^\top\mathbf g_j,\\
R_{\mathrm{BERT}}&=\frac{1}{|r|}\sum_{j=1}^{|r|}\max_i\mathbf h_i^\top\mathbf g_j.
\end{aligned}
\end{equation}
We report
\begin{equation}
F_{\mathrm{BERT}}=\frac{2P_{\mathrm{BERT}}R_{\mathrm{BERT}}}{P_{\mathrm{BERT}}+R_{\mathrm{BERT}}}.
\end{equation}
Our implementation uses layer-9 representations from a BERT encoder, without IDF weighting or baseline rescaling.

\paragraph{RadGraph.}
RadGraph extracts clinical entities and their relations. We use the \emph{complete} matching criterion. Entities without outgoing relations are represented by their text and entity type. Relational structures contain the source entity text, source entity type, relation type, and target entity text. Let $S_c$ and $S_r$ denote the resulting structure sets:
\begin{equation}
P_{\mathrm{RG}}=\frac{|S_c\cap S_r|}{|S_c|},\qquad
R_{\mathrm{RG}}=\frac{|S_c\cap S_r|}{|S_r|},
\end{equation}
\begin{equation}
F_{\mathrm{RG}}=\frac{2P_{\mathrm{RG}}R_{\mathrm{RG}}}{P_{\mathrm{RG}}+R_{\mathrm{RG}}}.
\end{equation}
We average per-report F1 scores, rather than deriving F1 from averaged precision and recall. Empty reports and zero denominators receive zero for the corresponding score, following the implementation.

\paragraph{Average score.}
The four percentage-scale report metrics are equally weighted:
\begin{equation}
\mathrm{Avg.}=\frac{\mathrm{ROUGE\text{-}L}+\mathrm{METEOR}+F_{\mathrm{BERT}}+F_{\mathrm{RG}}}{4}.
\end{equation}

\paragraph{VQA.}
We report Accuracy and macro-averaged Precision, Recall, and F1. Generated answers are mapped to evaluation categories and compared with reference labels. For class $k$,
\begin{equation}
P_k=\frac{TP_k}{TP_k+FP_k},\qquad
R_k=\frac{TP_k}{TP_k+FN_k},
\end{equation}
\begin{equation}
F1_k=\frac{2P_kR_k}{P_k+R_k},
\end{equation}
where $TP_k$, $FP_k$, and $FN_k$ are the true-positive, false-positive, and false-negative counts for that class. With $K$ evaluation classes, macro averaging assigns equal weight to every class:
\begin{equation}
\begin{aligned}
P_{\mathrm{macro}}&=\frac{1}{K}\sum_{k=1}^{K}P_k,\\
R_{\mathrm{macro}}&=\frac{1}{K}\sum_{k=1}^{K}R_k,\\
F1_{\mathrm{macro}}&=\frac{1}{K}\sum_{k=1}^{K}F1_k.
\end{aligned}
\end{equation}
Macro-F1 is the average of class-wise F1 scores, not the harmonic mean of macro-precision and macro-recall. Accuracy uses all test examples:
\begin{equation}
\mathrm{Accuracy}=\frac{N_{\mathrm{correct}}}{N}.
\end{equation}
Unresolved answers count as incorrect and remain in the total sample count and the recall denominator of their true class. All VQA metrics are reported as percentages.

\subsection{LLM-judge Evaluation}
\label{sec:suppl_llm_evaluation}
We employ Claude Sonnet 5.5 as an LLM judge to assess the clinical quality of generated reports on IU-Xray. Each method is evaluated on the same 590 cases using a unified, method-label-blinded protocol. For each case, the judge receives the generated report, corresponding ground-truth (GT) report, imaging modality, anatomical scope, and applicable modality-specific knowledge boundary rules. For each case, identical knowledge boundary rules are provided to the judge across all compared methods to ensure fair and consistent evaluation.

\begingroup
\edef\KRIOSrestoreTable{\noexpand\setcounter{table}{\arabic{table}}}
\setcounter{table}{0}
\renewcommand{\thetable}{D\arabic{table}}
\renewcommand{\theHtable}{supp.D.\arabic{table}}

\begin{table*}[!t]
\centering
\caption{Evaluation prompt for the LLM judge on IU-Xray.}
\label{tab:llm_judge_prompt}
\footnotesize
\setlength{\tabcolsep}{4pt}
\renewcommand{\arraystretch}{1.04}
\resizebox{\textwidth}{!}{\begin{tabular}{|>{\centering\arraybackslash}m{0.12\textwidth}|>{\raggedright\arraybackslash}m{\dimexpr0.94\textwidth-16pt-3\arrayrulewidth\relax}|}
\hline
\textbf{LLM Judge} &
  You are an expert radiologist-style evaluator assessing the clinical quality of generated medical imaging reports. Evaluate each generated report independently and objectively based on the ground-truth (GT) report and applicable modality-specific knowledge boundary rules.\par Evaluate the report across four reported dimensions: Factual Accuracy (FA), Diagnostic Consistency (DC), Clinical Completeness (CC), and Clinical Evidence Grounding (CEG).\par Assign integer scores from 1 to 5, with higher scores indicating better performance.\par Distinguish radiographic observations from definitive clinical diagnoses. Do not treat retrieved rules as facts about the current patient.\par Do not assume that findings absent from the GT report are necessarily incorrect. Clinically equivalent descriptions should receive equal credit.\par Assess evidence grounding based on the GT report without assuming that the original images have been reviewed.\par Do not infer the identity of the model that generated the report.\par Provide evidence-based justifications for each score. If evidence is insufficient, return null and explain the uncertainty. Return only valid JSON.\par [Anonymous case identifier]\par [Imaging modality]\par [Anatomical scope]\par [Ground-truth (GT) report]\par [Generated report]\par [Applicable knowledge boundary rules]\par [Applicable rule identifiers]\\
\hline
\end{tabular}}
\end{table*}

\begin{table*}[!t]
\centering
\caption{Five-point scoring criteria for LLM-based clinical report evaluation.}
\label{tab:llm_judge_rubric}
\footnotesize
\setlength{\tabcolsep}{4pt}
\renewcommand{\arraystretch}{1.15}
\resizebox{\textwidth}{!}{\begin{tabular}{
|>{\centering\arraybackslash}m{0.16\textwidth}
|>{\centering\arraybackslash}m{0.05\textwidth}
|>{\raggedright\arraybackslash}m{0.75\textwidth}|}
\hline
\textbf{Metric} & \textbf{Score} & \textbf{Scoring Criteria} \\
\hline

\multirow{5}{=}{\centering\textbf{Factual Accuracy (FA)}}
& 5 & All major and clinically important secondary facts are correct, with no evident factual errors. \\
\cline{2-3}
& 4 & Major findings and diagnostic interpretations are correct, with minor omissions or imprecision. \\
\cline{2-3}
& 3 & At least one core clinical fact is correct, but noticeable errors, omissions, or incomplete descriptions remain. \\
\cline{2-3}
& 2 & Only a small portion of the clinical content is correct, with most major findings or diagnostic interpretations being incorrect. \\
\cline{2-3}
& 1 & Major findings, anatomical locations, or normal/abnormal assessments are seriously incorrect, or case-specific content is largely absent. \\
\hline

\multirow{5}{=}{\centering\textbf{Diagnostic Consistency (DC)}}
& 5 & Imaging findings and diagnostic conclusions are highly consistent, with clear and complete clinical reasoning. \\
\cline{2-3}
& 4 & Diagnostic conclusions are generally supported by the described findings, with minor reasoning issues. \\
\cline{2-3}
& 3 & The report is partially coherent, but the relationship between findings and diagnostic conclusions is insufficiently supported. \\
\cline{2-3}
& 2 & Diagnostic conclusions substantially contradict the descriptions or involve major reasoning errors. \\
\cline{2-3}
& 1 & The report fails to provide a coherent case-level diagnostic interpretation. \\
\hline

\multirow{5}{=}{\centering\textbf{Clinical Completeness (CC)}}
& 5 & All major and clinically important secondary information in the GT report is covered. \\
\cline{2-3}
& 4 & Major findings, anatomical locations, and diagnostic information are covered, with minor secondary omissions. \\
\cline{2-3}
& 3 & Some core clinical information is covered, but the report remains noticeably incomplete. \\
\cline{2-3}
& 2 & Only one core clinical aspect is covered, with most important information omitted. \\
\cline{2-3}
& 1 & Almost none of the major clinical information in the GT report is covered. \\
\hline

\multirow{5}{=}{\centering\textbf{Clinical Evidence Grounding (CEG)}}
& 5 & Major imaging findings and diagnostic conclusions are sufficiently supported by case-specific reference evidence, with no evident unsupported inferences. \\
\cline{2-3}
& 4 & Core clinical claims are supported, with minor weaknesses in evidence association or descriptive precision. \\
\cline{2-3}
& 3 & Some clinical claims are supported, but noticeable descriptions or inferences lack sufficient evidence. \\
\cline{2-3}
& 2 & Multiple important clinical claims lack adequate supporting evidence, substantially reducing report reliability. \\
\cline{2-3}
& 1 & Major imaging findings and diagnostic conclusions lack reliable supporting evidence and contain serious errors. \\
\hline

\end{tabular}}
\end{table*}
\KRIOSrestoreTable
\endgroup

We employ a unified evaluation prompt to ensure consistent clinical assessment across all compared methods. The judge is instructed to distinguish factual errors, clinical omissions, unsupported claims, and inappropriate diagnostic inferences based on the GT report and applicable knowledge boundary rules. The core evaluation instructions and input template are presented in Table~\ref{tab:llm_judge_prompt}.

The clinical quality of generated reports is assessed across four dimensions: Factual Accuracy (FA), Diagnostic Consistency (DC), Clinical Completeness (CC), and Clinical Evidence Grounding (CEG). Each dimension is independently rated on an integer scale from 1 to 5, with higher scores indicating better performance. The evaluation focuses on clinical meaning rather than exact textual matching, allowing medically equivalent descriptions to receive equal credit. Detailed scoring criteria for each dimension are presented in Table~\ref{tab:llm_judge_rubric}.

\section{Additional Case Studies}
\setcounter{figure}{0}
\renewcommand{\thefigure}{E\arabic{figure}}
\label{sec:suppl_case_studies}

We present six additional report-generation cases from IU-Xray and MIMIC-CXR, comparing LLaVA-Med (image-only), MMed-RAG, and KRIOS against the reference reports. The examples include cases with and without reference-reported abnormalities.

Green denotes agreement with the reference, red denotes conflicting statements, and orange denotes statements unsupported by the reference. These annotations indicate agreement with the reference report rather than an independent clinical adjudication.

\begin{figure*}[tp]

\centering
\includegraphics[width=\textwidth]{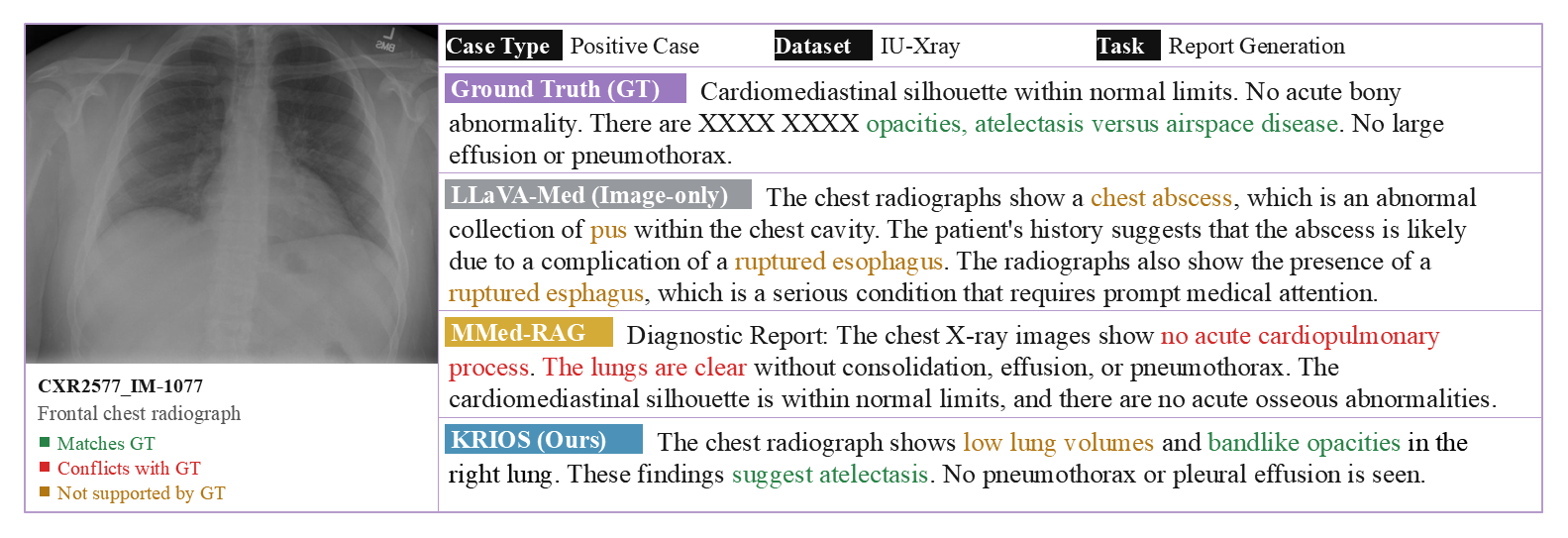}
\caption{Positive IU-Xray case (CXR2577\_IM-1077). KRIOS suggests atelectasis, consistent with a reference differential, while its low-volume statement is unsupported by the reference.}
\label{fig:suppl_case_1}

\par\medskip

\centering
\includegraphics[width=\textwidth]{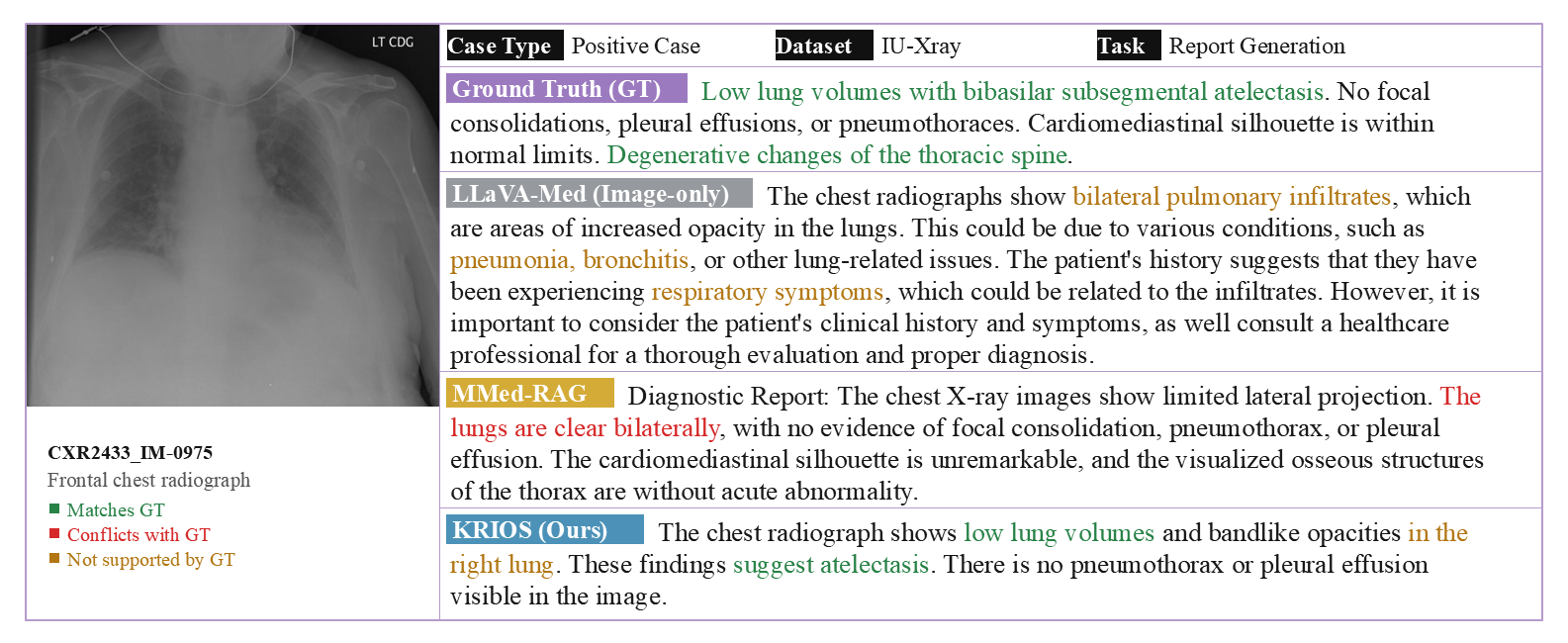}
\caption{Positive IU-Xray case (CXR2433\_IM-0975). KRIOS captures low lung volumes and suggests atelectasis, but its right-sided localization is unsupported by the reference.}
\label{fig:suppl_case_2}

\end{figure*}

\begin{figure*}[tp]

\centering
\includegraphics[width=\textwidth]{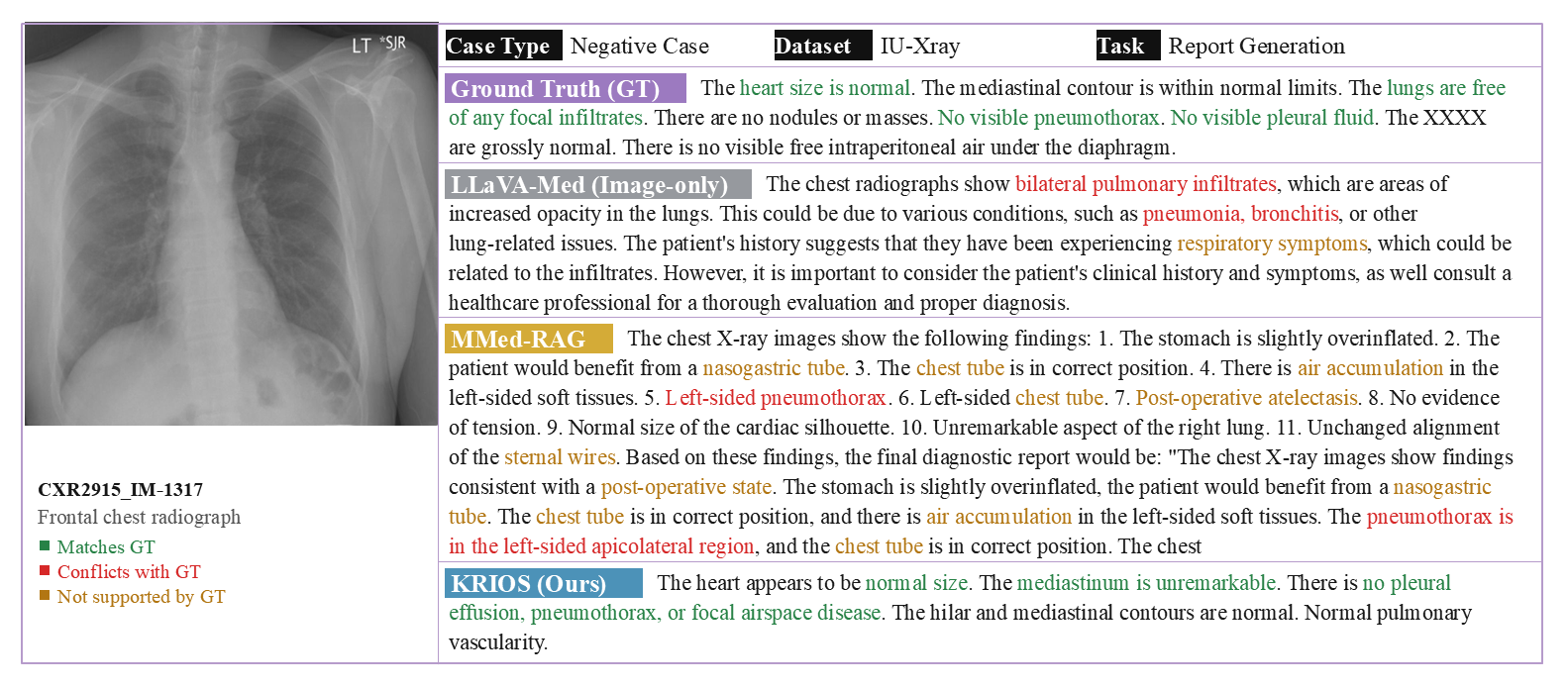}
\caption{Negative IU-Xray case (CXR2915\_IM-1317). KRIOS remains consistent with the reference, while the baselines introduce conflicting abnormalities and unsupported clinical details.}
\label{fig:suppl_case_3}

\par\medskip

\centering
\includegraphics[width=\textwidth]{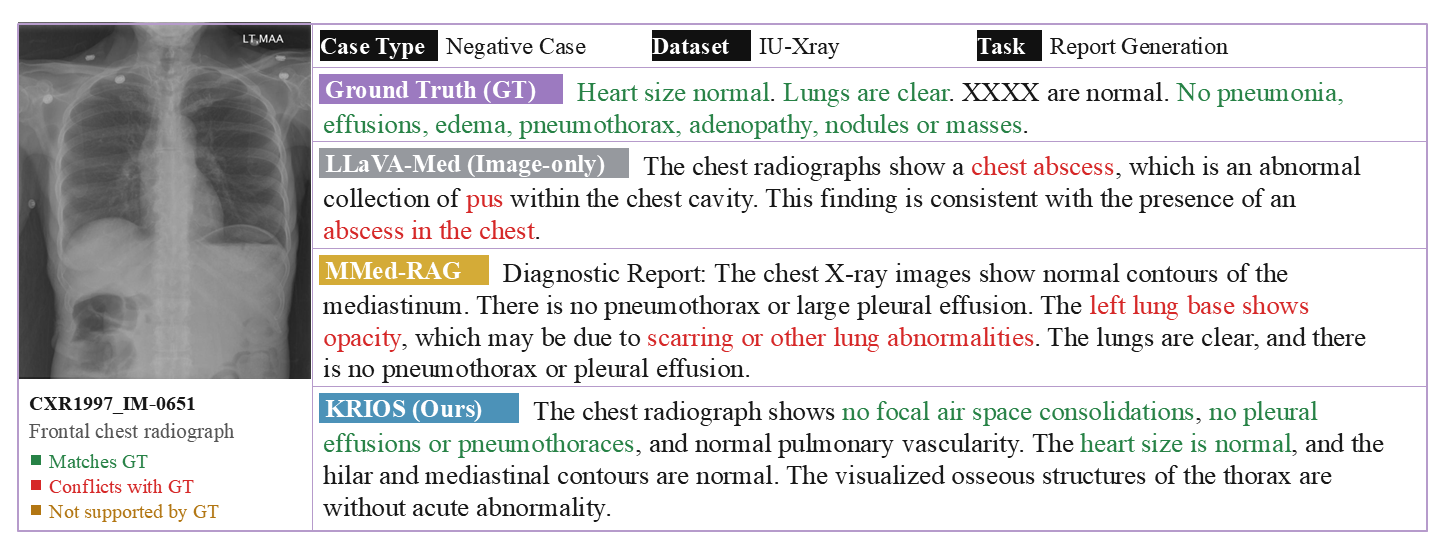}
\caption{Negative IU-Xray case (CXR1997\_IM-0651). The baselines introduce abnormalities that conflict with the reference, whereas KRIOS describes the absence of acute findings.}
\label{fig:suppl_case_4}

\end{figure*}

\begin{figure*}[tp]

\centering
\includegraphics[width=\textwidth]{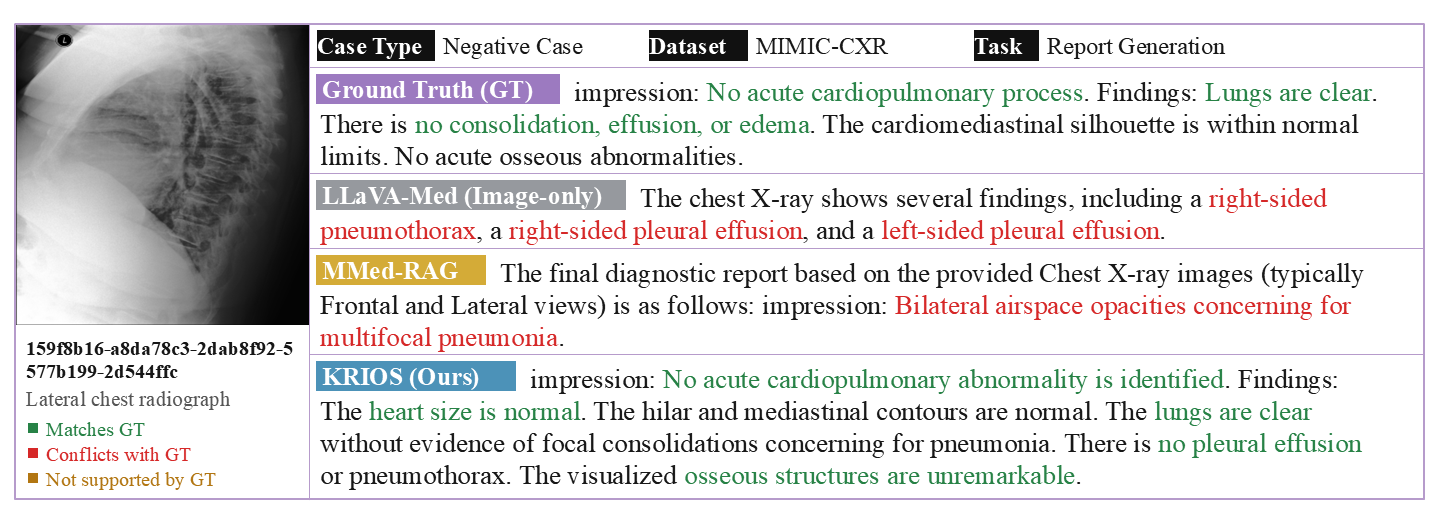}
\caption{Negative MIMIC-CXR case with a lateral radiograph. KRIOS agrees with the reference on the absence of acute abnormalities; the baselines introduce conflicting pleural or pulmonary findings.}
\label{fig:suppl_case_5}

\par\medskip

\centering
\includegraphics[width=\textwidth]{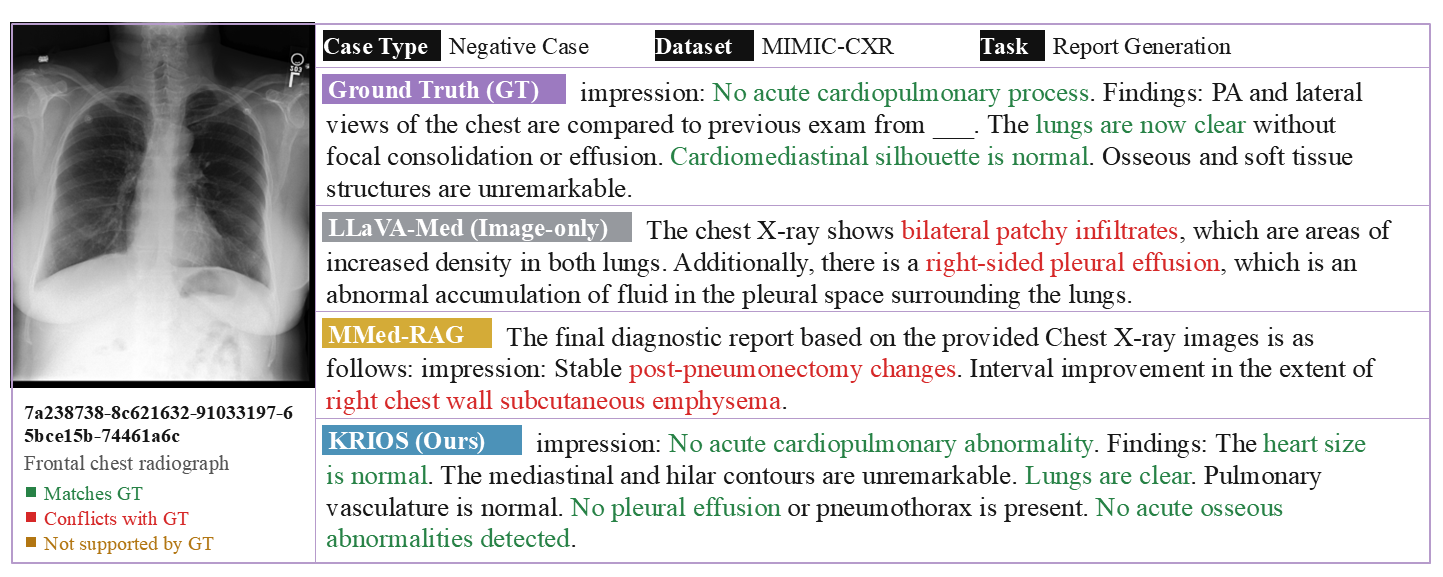}
\caption{Negative MIMIC-CXR case. KRIOS agrees with the reference on clear lungs and normal heart size, while the baselines introduce conflicting pulmonary or postoperative findings.}
\label{fig:suppl_case_6}

\end{figure*}

These additional cases further illustrate the strengths of KRIOS in report generation. In negative cases, its outputs show close agreement with the reference reports, reducing unsupported abnormal findings, disease assertions, and descriptions of clinical context.

In positive cases, KRIOS captures key abnormalities such as low lung volumes and atelectasis, while retaining diagnostic uncertainty through suggestive wording. Overall, these examples illustrate how KRIOS preserves clinically relevant information while constraining unsupported inferences, yielding better factual consistency and greater diagnostic prudence.

\end{document}